%% file: main.tex
\documentclass[sigconf,nonacm,pbalance]{acmart}

\usepackage{bm}
\usepackage{xspace}
\usepackage{multirow}
\usepackage{makecell}
\usepackage{subcaption}
\usepackage{placeins}   
\renewcommand{\dbltopfraction}{0.75}
\input{macros}

\setcopyright{none}
\renewcommand\footnotetextcopyrightpermission[1]{}

\begin{document}

\title{When Road IDs Do Not Transfer: Road-Set-Adaptive Trajectory Recovery Across Cities}

\author{Minghao Chen}
\affiliation[obeypunctuation=true]{%
  \institution{Zhejiang University}, \country{China}}
\email{mh.chen@zju.edu.cn}

\author{Youhao Huang}
\affiliation[obeypunctuation=true]{%
  \institution{Zhejiang University}, \country{China}}
\email{hyouhao@zju.edu.cn}

\author{Ziquan Fang}
\affiliation[obeypunctuation=true]{%
  \institution{Zhejiang University}, \country{China}}
\email{zqfang@zju.edu.cn}

\author{Yunjun Gao}
\affiliation[obeypunctuation=true]{%
  \institution{Zhejiang University}, \country{China}}
\email{gaoyj@zju.edu.cn}

\input{sections/0_abstract}




\maketitle

\raggedbottom

\input{sections/1_introduction}
\input{sections/2_related_work}
\input{sections/3_preliminaries}

\input{sections/4_method}
\input{sections/5_experiments}
\input{sections/6_conclusion}

\FloatBarrier
\bibliographystyle{ACM-Reference-Format}
\bibliography{refs}

\appendix
\input{sections/appendix}

\end{document}

%% file: macros.tex
\newcommand{\method}{Roamer\xspace}
\newcommand{\appref}[1]{\textbf{\underline{Appendix~\ref{#1}}}}

\newcommand{\ie}{i.e.,\xspace}
\newcommand{\eg}{e.g.,\xspace}

\newcommand{\R}{\mathbb{R}}
\newcommand{\G}{\mathcal{G}}
\newcommand{\V}{\mathcal{V}}
\newcommand{\E}{\mathcal{E}}
\newcommand{\Obs}{\mathcal{O}}
\newcommand{\Mis}{\mathcal{M}}
\newcommand{\Cand}{\mathcal{C}}
\newcommand{\LN}{\mathrm{LN}}
\newcommand{\MLP}{\mathrm{MLP}}

\newcommand{\softmax}{\mathrm{softmax}}
\newcommand{\vect}[1]{\mathbf{#1}}
\newcommand{\bz}{\mathbf{z}}
\newcommand{\hz}{\hat{\mathbf{z}}}
\newcommand{\bx}{\mathbf{x}}
\newcommand{\bh}{\mathbf{h}}
\newcommand{\bp}{\mathbf{p}}
\newcommand{\bq}{\mathbf{q}}
\newcommand{\bmm}{\mathbf{m}}
\newcommand{\bW}{\mathbf{W}}
\newcommand{\ind}{\mathbf{1}}

\newcommand{\Xtraj}{\mathcal{X}}         
\newcommand{\Ytraj}{\mathcal{Y}}         
\newcommand{\Data}{\mathcal{D}}          
\newcommand{\src}{\mathrm{src}}          
\newcommand{\tgt}{\mathrm{tgt}}          
\newcommand{\dist}{\mathrm{dist}}        
\newcommand{\sigmoid}{\mathrm{sigmoid}}  
\newcommand{\bzr}{\bar{\mathbf{z}}}      

\newcommand{\tabcapskip}{}



\makeatletter
\newtheoremstyle{acmdefinition}%
  {2pt plus 1pt}
  {2pt plus 1pt}
  {\@acmdefinitionbodyfont}
  {\@acmdefinitionindent}
  {\@acmdefinitionheadfont}
  {.}
  {.5em}
  {\thmname{#1}\thmnumber{ #2}\thmnote{ {\@acmdefinitionnotefont(#3)}}}
\makeatother

\theoremstyle{acmdefinition}

\usepackage{needspace}
\makeatletter
\@secpenalty=\z@
\makeatother

%% file: sections/0_abstract.tex
\begin{abstract}

Road-level trajectory recovery reconstructs traversed road segments from sparse GPS observations, supporting location-based Web services. Cross-city recovery remains challenging when the target road network has no reusable road IDs and its attributes and spatial layout differ from those of the source city. Existing approaches face two limitations: road-level transfer models rely on city-specific road IDs and output layers that cannot be directly reused on a new network, whereas transferable coordinate-based models require a separate map-matching stage to obtain road-level trajectories, introducing additional matching errors.

We propose \textbf{\method}, a road-set-adaptive framework for direct cross-city road-level trajectory recovery. \method employs an ID-free road-scoring mechanism that encodes roads from their attributes, geometry, and turn-annotated connectivity using a shared encoder, enabling road recovery over different road sets without rebuilding city-specific output layers. To distinguish roads with similar intrinsic features, it constructs a trip-conditioned road table that augments road representations with their relative spatial relations to visible observations. A directional gap-to-map retrieval module retrieves road evidence for each observation gap, preserving upstream and downstream connectivity to support inference of the missing road sequence. A pre-trained language model adapted via low-rank adaptation (LoRA) integrates retrieved map evidence with trajectory observations to jointly recover missing roads and moving ratios. Experiments show that \method i) improves cross-city trajectory recovery accuracy by 18.75\%--44.64\% and reduces MAE by 23.73\%--51.83\% over the strongest baselines, across six transfer directions and three sparsity levels; ii) achieves the best single-city trajectory recovery accuracy among 12 baselines; and iii) demonstrates model robustness and scalability.

\end{abstract}

%% file: sections/1_introduction.tex
\section{Introduction}
\label{sec:intro}

Location-based Web services, including ride-hailing~\cite{ridesharing}, travel-time estimation~\cite{wdr}, fleet management~\cite{fleet}, and traffic analytics~\cite{urbancomputing}, rely on vehicle trajectories collected from mobile devices. To conserve energy and bandwidth, these devices often report a GPS position only once every one to several minutes, whereas the services need to know where a vehicle is at almost every moment. \textbf{Road-level trajectory recovery} bridges this gap: given a sparse sequence of GPS points, it reconstructs the vehicle's route on the road network by recovering, at every time step of a regular timeline, both the road segment the vehicle occupies and the fraction of that segment it has traveled, termed the moving ratio~\cite{mtrajrec}.

Deep model–based methods~\cite{rntrajrec,mmstged,plmtrajrec} have achieved considerable success. Trained on large sets of densely labeled trajectories, these methods can now recover roads accurately within a city. However, when a service expands to a new city, 
training a well-designed recovery model from scratch is very time-consuming. For example, on our Chengdu data at $\rho=1/8$ (the keep ratio of sparse trajectories), MM-STGED~\cite{mmstged} requires 348.49 minutes (about 5.81 hours) per training epoch on a single NVIDIA A40 GPU (Table~\ref{tab:efficiency}). This raises a practical question: \emph{can a well-trained trajectory recovery model in one city be \textbf{effectively transferred to a new city where labeled trajectories are few or absent?}}

\begin{figure}[t]
  \centering

  \includegraphics[width=\columnwidth]{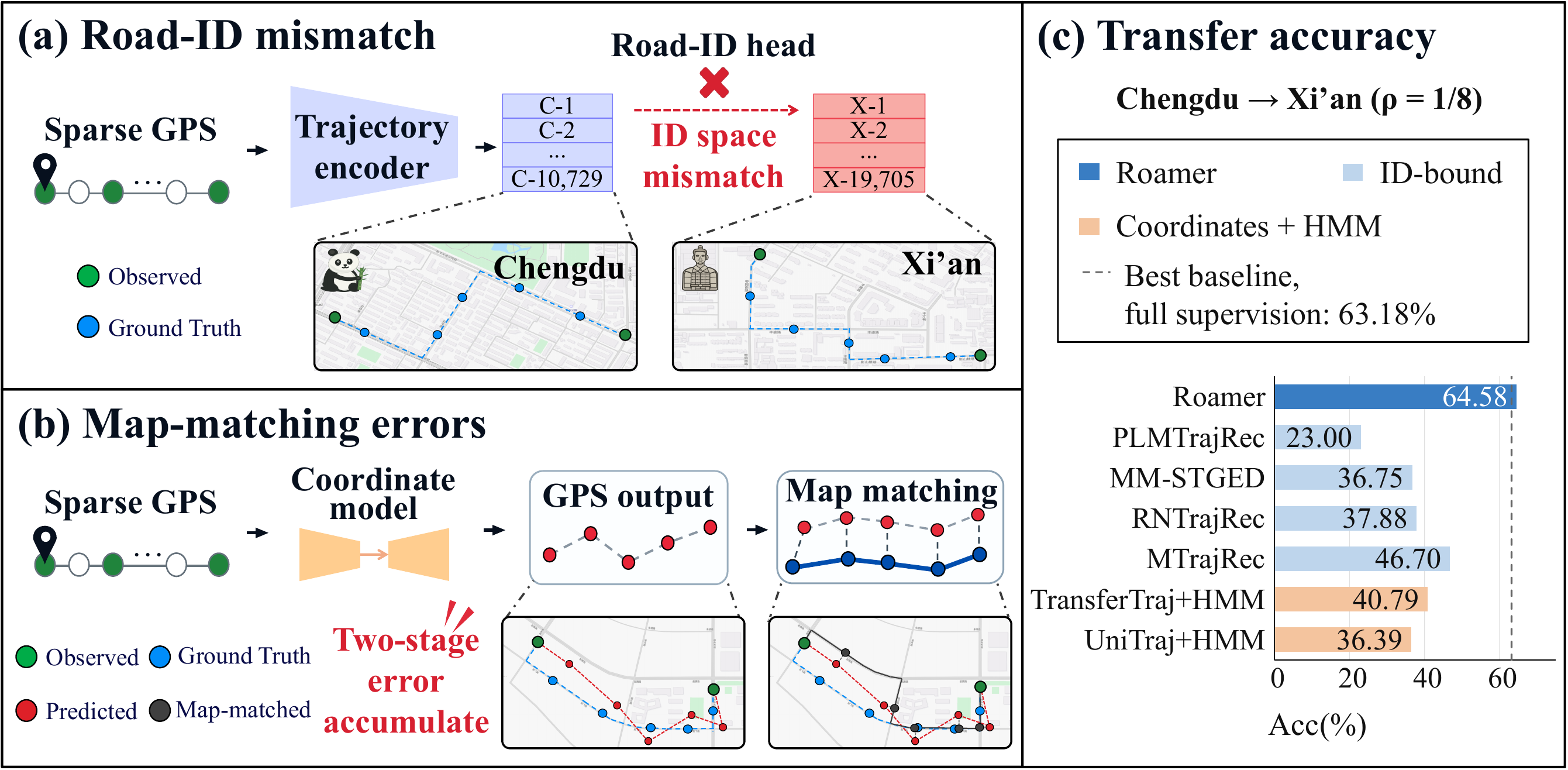}
  \caption{Cross-city trajectory recovery: (a) ID-bound models; (b) coordinate-based models; (c) Chengdu$\to$Xi'an ($\rho=1/8$).}

  \label{fig:intro}
  \Description{Illustration of road-ID mismatch and coordinate-based recovery, followed by accuracy bars for adaptation from Chengdu to Xi'an. Pale blue bars denote ID-bound baselines, pale orange bars denote coordinate-based baselines, and the blue bar denotes Roamer. The dashed line marks the best fully supervised baseline.}
\end{figure}

Representative road-level models~\cite{mtrajrec,rntrajrec,mmstged,plmtrajrec} cannot directly reuse all road-specific parameters across cities, because these parameters are bound to the road IDs of the training city. As shown in Fig.~\ref{fig:intro}(a), a typical model trained in Chengdu learns an embedding for each of Chengdu's 10,729 road segments and recovers the road at every time step with a 10,729-way classifier. Consider transferring this model to Xi'an, which has 19,705 road segments, none of which correspond to a road ID in Chengdu. Consequently, both the embedding table and the classifier must be rebuilt and relearned from the few Xi'an labels. More importantly, much of what the model has learned about roads in Chengdu is lost. As Fig.~\ref{fig:intro}(c) shows, after adaptation with 5,000 Xi'an trajectories, these models reach only 23.00\%--46.70\% accuracy, whereas the best of them, PLMTrajRec, reaches 63.18\% when trained on the full Xi'an training set.

Recently, many studies have sought transferable trajectory models~\cite{transfertraj,unitraj} that avoid relying on road IDs by recovering GPS coordinates instead of roads. As shown in Fig.~\ref{fig:intro}(b), applying such models to road-level trajectory recovery requires two stages. The model first fills in coordinates between sparse observations, and then a separate matcher, typically a hidden Markov model (HMM)~\cite{hmm}, converts the recovered coordinates into roads and aligns them to the timeline. However, coordinate proximity does not guarantee the correct road identity, since a small displacement near parallel streets or an intersection can change the matched road. Moreover, the downstream road decision does not train the coordinate-recovery model to resolve this ambiguity. Matching can correct some coordinate errors, but an incorrect recovered path can also lead it to select a wrong road sequence. As shown in Fig.~\ref{fig:intro}(c), this mismatch between coordinate recovery and road-level evaluation limits transfer: on Chengdu-to-Xi'an, TransferTraj and UniTraj followed by HMM matching reach 40.79\% and 36.39\% accuracy, respectively.

\textbf{Target.} In contrast to the above two paradigms, we study \emph{direct, road-set-adaptive trajectory recovery across cities}. A model is trained on a source road network with densely labeled trajectories. At deployment, the target road network is available, but target trajectory labels may be scarce or entirely unavailable. Given sparse target observations, the model must directly recover the road and moving ratio at each missing step, without reconstructing city-specific output layers or introducing a separate coordinate-to-road matching stage. The central question is: \emph{How can a model transfer knowledge learned from a source city to represent and identify unseen target roads when road IDs are not reusable across cities and road attributes, connectivity, and spatial layouts may all change?} Addressing this question raises three challenges.

\textbf{Challenges.} \textbf{C1: How can road-level trajectory recovery transfer to a different road set?} Different cities have different numbers of roads and unrelated road IDs, making a source-city classifier tied to a fixed output space inapplicable to a new network. Beyond this output-space mismatch, road attributes, connectivity patterns, and urban layouts may also differ substantially, even between Chengdu and Xi'an, and more markedly between Chinese cities and Porto. The key challenge is to transfer road-level trajectory recovery through shared representations and a road-scoring mechanism that are independent of city-specific road identities and the target road-set size. \textbf{C2: How can the observed trip disambiguate structurally similar roads?} Only making unseen roads representable and scorable does not necessarily make them distinguishable when multiple roads exhibit similar characteristics. Even within a single city, distinct roads may share attributes such as road class, lane count, direction, and local connectivity. This ambiguity is particularly challenging across cities, where source-road identities cannot provide reliable disambiguation cues. Consequently, road attributes and local structure alone are insufficient to determine which candidate road the trip actually traverses. \textbf{C3: How can the missing path be inferred between sparsely sampled observations?} When observations are separated by several minutes, multiple feasible road sequences may connect two consecutive observations. As the gap grows, the endpoints impose weaker constraints on intermediate roads, leaving more candidate sequences plausible. Therefore, independently scoring roads based on their attributes and compatibility with the observed trip is insufficient to recover a coherent road sequence. The key challenge is to reason over the road connectivity within each gap by retrieving relevant map evidence that indicates where candidate roads lead and from where they can be reached, thereby recovering the intermediate road sequence consistent with the observed trajectory.

To address these challenges, we propose \textbf{\method}, a framework for direct road-level trajectory recovery whose trainable parameter shapes are independent of the target road set. At deployment, the target road network can be loaded without reinitializing city-specific output layers; the source-trained model can be applied directly or fine-tuned using available target trajectories. For \textbf{C1}, we develop an \textbf{ID-free road-scoring} mechanism. A shared encoder derives each road representation from its attributes, geometry, and turn-annotated connectivity, while a parameter-shared pointer scores roads in the loaded network. Because neither component depends on city-specific road IDs or the number of roads, the same mechanism can operate on different road sets without rebuilding its output layer. For \textbf{C2}, we introduce a \textbf{trip-conditioned road table} that augments each road's intrinsic representation with its relative spatial relationships to the visible observations in the current trip. These relative offsets provide trip-specific evidence in a coordinate-independent form, helping distinguish roads that are similar in attributes and local structure but differ in their compatibility with the observed trajectory. The resulting road table thus serves as a shared, trip-specific representation of the target map. For \textbf{C3}, we design a \textbf{directional gap-to-map retrieval} mechanism. For each gap, it retrieves relevant roads from the trip-conditioned road table while preserving directional evidence about where those roads lead and from where they can be reached. The retrieved map tokens are combined with prompt and trajectory tokens and processed by a pre-trained language model (PLM) adapted via low-rank adaptation (LoRA)~\cite{lora}. This gap-specific map context enables the model to reason about plausible road sequences between observations and jointly recover the missing road sequence and moving ratios. Overall, this paper makes the following contributions.

\begin{itemize}

\item We study cross-city road-level trajectory recovery when source and target road IDs do not correspond and the target city has few or no labeled trajectories. We investigate this setting with \method, whose parameters are independent of the road IDs of any city.
\item We propose a trip-conditioned road table that represents every road relative to the observations of the current trip. It separates roads that their attributes alone cannot distinguish, and the same table serves map retrieval, road scoring, and ratio estimation, so that completion and output rely on consistent road semantics.
\item We propose directional gap-to-map retrieval, which lets every gap read the roads it likely traverses, together with their downstream and upstream connections, from the road table before completion, and brings this gap-specific map evidence into a pre-trained language model.
\item Extensive experiments on three datasets, six transfer directions, and three sparsity levels against 12 single-city and 6 cross-city baselines show that \method achieves the best single-city and cross-city recovery performance.

\end{itemize}

%% file: sections/2_related_work.tex
\section{Related Work}
\label{sec:related}

\subsection{Road Network Trajectory Recovery}
\label{sec:related:road}

\textbf{(1) Recover-then-match.} Early pipelines recover a trajectory in free space and then map-match it onto the road network~\cite{hmm}, using linear interpolation~\cite{linear}, popular-route inference~\cite{mpr}, or deep recovery models such as DHTR~\cite{dhtr}. In this paradigm, the recovery model never sees road identities, so the road decision is deferred to a separate matcher. This decoupling is convenient, but the matcher cannot correct a recovered path that is geometrically plausible yet topologically wrong, and the recovery model is never trained to resolve road-level ambiguity.

\textbf{(2) Direct road-and-ratio recovery.} MTrajRec~\cite{mtrajrec} jointly recovers roads and moving ratios through multi-task sequence-to-sequence learning. RNTrajRec~\cite{rntrajrec} incorporates road-network structure and a spatio-temporal Transformer; MM-STGED~\cite{mmstged} models micro- and macro-level spatio-temporal graphs; PLMTrajRec~\cite{plmtrajrec} adapts a pre-trained language model with prompts for different sampling intervals. Other methods decode positions along matched routes~\cite{trmma}, learn time-aware dynamics~\cite{tedtrajrec}, model dual offsets and dynamic transitions~\cite{dtptrajrec}, or use federated training~\cite{lighttr,lighttrplus}. Despite their different designs, their road embeddings, output layers, or both are indexed by the road IDs of the training city. A target city with a different road set and no ID correspondence therefore forces these layers to be rebuilt and relearned from the few target labels, discarding much of what the source city taught the model. 

\textit{In contrast, \method removes the dependence on city-specific road IDs. A shared attribute-and-topology encoder embeds every road of the loaded network, and a pointer over the road set scores these embeddings without any parameter sized by the number of roads. This design lets all learned parameters carry over to unseen target roads, whereas the ID-bound embeddings and output layers of MTrajRec, RNTrajRec, MM-STGED, and PLMTrajRec must be rebuilt for each new city. Relative to PLMTrajRec, which also adapts a pre-trained language model, \method additionally supplies the model with directional map evidence retrieved for each observation gap, rather than relying on prompts alone. The trip-conditioned road table connects this evidence to the road pointer and the ratio head, so that trajectory completion and prediction share the same road representations.}

\subsection{Transferable Trajectory Modeling/Recovery}
\label{sec:related:transfer}

\textbf{(1) General and cross-city trajectory models.} General trajectory models such as UVTM~\cite{uvtm}, BIGCity~\cite{bigcity}, and MetaTRL~\cite{metatrl} study representations for multiple tasks, datasets, or cities. UVTM recovers road segments and moving ratios, and BIGCity recovers the road segments of missing points without moving ratios; both train and evaluate recovery within a single city using road-set-sized classifiers. Cross-city human mobility research addresses related generation and prediction tasks: He et al.~\cite{mobilitynewcity} transfer travel intentions and route preferences for trajectory generation, COLA~\cite{cola} shares attention across cities while retaining city-specific modules for trajectory simulation, and ReLoX~\cite{relox} uses representations relative to the current location for zero-shot next-location prediction. These models establish that representations can be shared across cities, but none of them recovers a road segment and moving ratio at every step of a prescribed timeline in a city whose road IDs are unseen during training.

\looseness=-1 \textbf{(2) Transferable recovery with coordinate outputs.} TransferTraj~\cite{transfertraj} transfers vehicle trajectory learning across regions and tasks, and UniTraj~\cite{unitraj} pre-trains on worldwide traces; both recover GPS coordinates. CROSSER~\cite{crosser} combines cross-domain transition-graph augmentation, structural representations, and a LoRA-adapted language model to estimate missing-point counts before recovering locations, and Ye et al.~\cite{rhtr} address recovery in underserved areas using location inference from Web crowdsourced data. These methods avoid road IDs, but their outputs are coordinates or locations: obtaining road-level results requires a separate matching and alignment stage, and the recovery model is not trained against road-level supervision. CROSSER further predicts missing locations rather than directed roads, and its structural representations are not conditioned on the specific trip being completed.

\textit{In contrast, \method transfers recovery directly at the road level: it jointly predicts a directed road segment and a moving ratio at every step of a prescribed timeline, avoiding the additional matching and alignment required by TransferTraj and UniTraj. Relative to CROSSER's transition-graph representations and missing-location recovery, \method conditions the target road network on the observed trip and retrieves both upstream and downstream road context for each gap, and it supervises the retrieval with the true roads traversed in the gap. Whereas ReLoX uses current-location-relative representations for next-location prediction, our road table relates every candidate road to all visible trip observations for full-trajectory completion. Sharing this table across retrieval, road scoring, and ratio estimation links transferable spatial conditioning to direct road-level outputs.}

%% file: sections/3_preliminaries.tex
\section{Preliminaries and Problem Formulation}
\label{sec:prelim}

\begin{definition}[Road network]
\label{def:rn}
The road network of a city is a directed graph $\G=(\V,\E)$. Each node $v\in\V$ is a directed road segment with an attribute vector $\vect{a}_v$ (\eg road class, number of lanes, speed limit, and length) and a polyline geometry. An edge $(v,v')\in\E$ indicates that a vehicle can move directly from $v$ to $v'$.
\end{definition}

Road segments are identified by IDs that are arbitrary within each city: the IDs of two cities do not correspond to each other, and the number of road segments $|\V|$ varies from city to city.

\begin{definition}[Map-matched and sparse trajectories]
\label{def:traj}
A trip is recovered on a regular timeline of $L$ time steps, where step $i\in\{1,\dots,L\}$ has timestamp $t_i=t_1+(i-1)\Delta$ and $\Delta$ is the sampling interval of the timeline. The \emph{map-matched trajectory} of the trip, $\Ytraj=\langle(y_i,r_i)\rangle_{i=1}^{L}$, specifies at every step the road segment $y_i\in\V$ that the vehicle occupies and its \emph{moving ratio} $r_i\in[0,1]$, \ie the fraction of $y_i$ already traveled. The \emph{sparse trajectory} of the trip, $\Xtraj=\langle(t_i,\bp_i)\rangle_{i\in\Obs}$, contains GPS points $\bp_i$ only at the steps in a subset $\Obs\subseteq\{1,\dots,L\}$. Here $\Obs$ holds the indices of the observed steps, whereas $t_i$ is the timestamp of step $i$.
\end{definition}

We list the observed steps in increasing order as $o_1<o_2<\dots<o_{|\Obs|}$ and call the remaining steps, $\Mis=\{1,\dots,L\}\setminus\Obs$, \emph{missing steps}; for brevity, the steps in $\Obs$ and $\Mis$ are also called \emph{observed points} and \emph{missing points}, respectively. Two consecutive observed steps $o_g$ and $o_{g+1}$ enclose \emph{gap} $g$, $g=1,\dots,G$, where $G=|\Obs|-1$. The keep ratio $\rho\approx|\Obs|/L$ measures how sparse the input is.

\textbf{Problem Definition} (Cross-city road-level trajectory recovery). A source city has road network $\G^{\src}=(\V^{\src},\E^{\src})$ and a set $\Data^{\src}$ of trips with map-matched trajectories, and a target city has road network $\G^{\tgt}=(\V^{\tgt},\E^{\tgt})$ and a set $\Data^{\tgt}$ of $N$ such trips. The task is to learn a recovery model on $\G^{\src}$ and $\Data^{\src}$, then transfer it to $\G^{\tgt}$, adapting on $\Data^{\tgt}$ when $N>0$. Given $\G^{\tgt}$ and a sparse target-city trajectory $\Xtraj$, the transferred model recovers a road segment $\hat{y}_i\in\V^{\tgt}$ and a moving ratio $\hat{r}_i\in[0,1]$ at every step $i\in\{1,\dots,L\}$ of the recovery timeline. Specifically, no correspondence between source and target road IDs is assumed. We consider three settings.

\textbf{i) Single-city setting.} The source and target cities are the same, and the model is trained on the full training set of this city.

\textbf{ii) Cross-city few-shot setting.} The two cities differ, so their road IDs do not correspond, and only a few target trips are labeled, $0<N\ll|\Data^{\src}|$; we use $N=5{,}000$ unless stated otherwise.

\textbf{iii) Cross-city zero-shot setting.} Given two cities and $N=0$: the target road network is loaded, and no target-city training is performed, so the source model is applied directly to the target city.

%% file: sections/4_method.tex
\section{Methodology}
\label{sec:method}

\begin{figure*}[t]
  \centering

  \includegraphics[width=0.9\textwidth]{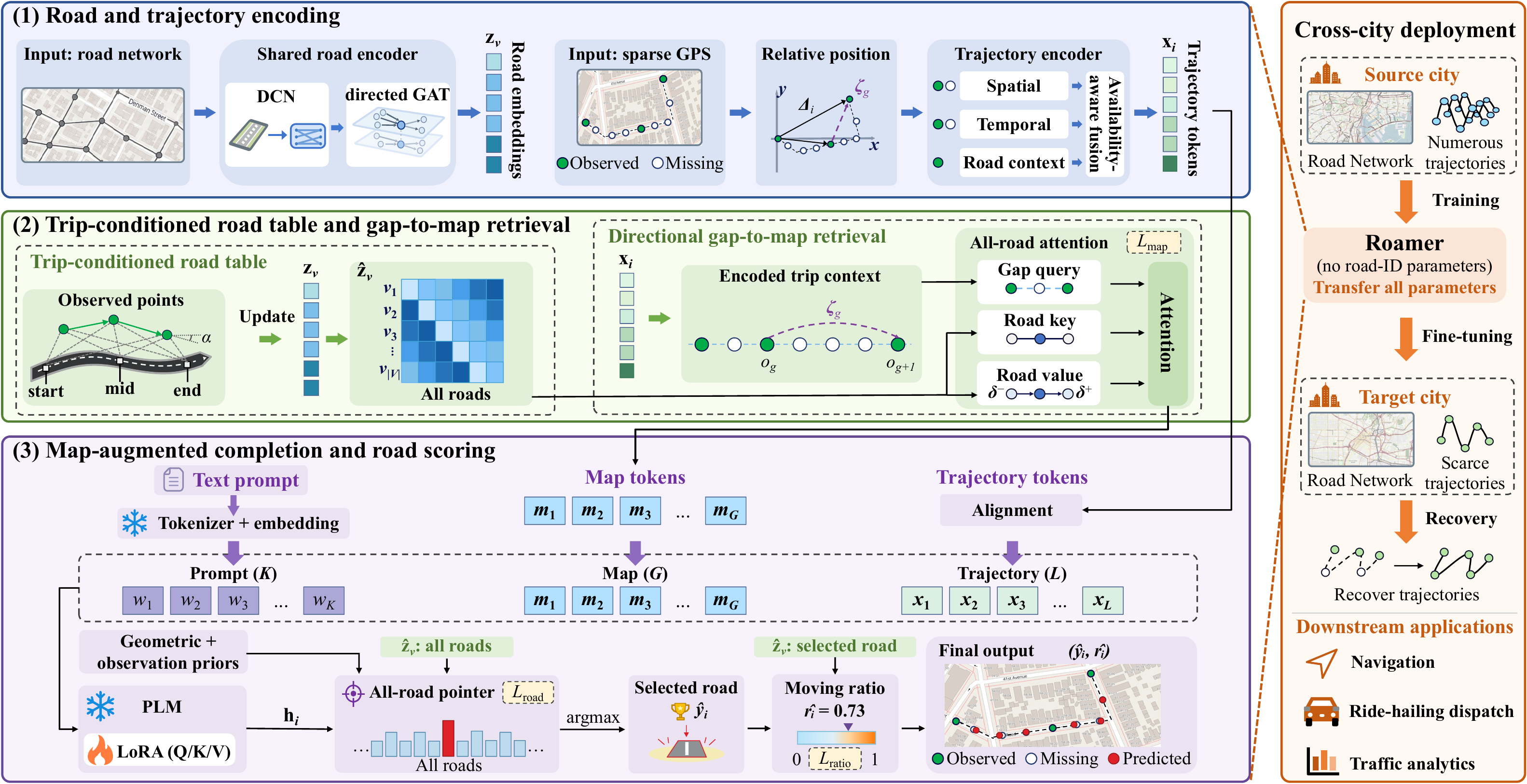}
  
  \caption{\method architecture for road-set-adaptive trajectory recovery across cities.}

  \label{fig:framework}
  \Description{Roamer architecture with shared encoding, trip-conditioned road representations, one directional map token per gap, bidirectional completion, and road scoring.}
\vspace{3.95pt}
\end{figure*}

\method follows one principle: \emph{no parameter is indexed by the road IDs of a particular city or sized by its number of roads}. Roads enter the model only through their attributes, geometry, connectivity, and relation to the current trip; trajectories only through quantities that do not depend on where the trip lies. As shown in Fig.~\ref{fig:framework}, \method encodes roads and trajectories (Sec.~\ref{sec:method:traj}), relates every road to the trip in a road table (Sec.~\ref{sec:method:table}), retrieves map evidence for every gap (Sec.~\ref{sec:method:retrieval}), completes the trajectory with a bidirectional backbone (Sec.~\ref{sec:method:completion}); all roads are then scored against the same table, moving ratio is estimated on the selected road (Sec.~\ref{sec:method:prediction}).

\subsection{Road and Trajectory Encoding}
\label{sec:method:traj}

This module represents roads and trajectories without road IDs or absolute locations, so that the same encoders apply to the road network of any city (C1). Road attributes, turn-annotated connectivity, and displacements within a trip keep their meaning across cities, whereas road IDs and coordinates do not. We therefore project GPS points and road geometry onto the planar UTM coordinates of the city, in which coordinate differences are metric displacements, and use only such differences. We first embed every road with a shared encoder and then turn every time step of the trip into a \emph{trajectory token} that describes the trip relative to itself.

\subsubsection{Shared Road Encoder}
\label{sec:method:static}
Each road has attributes $\vect{a}_v$ (Definition~\ref{def:rn}), and each edge $(v',v)\in\E$ has turn attributes $\vect{a}_{v'v}$ (Table~\ref{tab:features}), including the turn angle and whether the turn is straight, left, right, or a U-turn, with a dedicated self-loop flag. A deep cross network (DCN)~\cite{dcn} maps $\vect{a}_v$ to $\bz_v^{(0)}\in\R^{d_z}$. Relation-aware graph attention~\cite{gat,rfn} propagates information along the driving direction, incorporating turn attributes in both attention weights and messages. At layer $\ell$, the aggregated message $\vect{k}_v^{(\ell)}$ is
\begin{gather}
\label{eq:gat}
\vect{k}^{(\ell)}_v=\big\Vert_{h=1}^{H_{\mathrm{g}}}\,\mathrm{ELU}\Big(\sum\nolimits_{v'\in\mathcal{N}^{\mathrm{in}}(v)\cup\{v\}}\alpha^{h}_{v'v}\big(\tilde{\bz}^{h}_{v'}+\tilde{\vect{a}}^{h}_{v'v}\big)\Big),\\
\label{eq:gatatt}
\alpha^{h}_{v'v}=\softmax_{v'}\Big(\mathrm{LeakyReLU}\big(\vect{u}_h^{\top}[\tilde{\bz}^{h}_{v}\Vert\tilde{\bz}^{h}_{v'}\Vert\tilde{\vect{a}}^{h}_{v'v}]\big)\Big),
\end{gather}
where $\tilde{\bz}^{h}_{v}=\bW^{h}_{\mathrm{n}}\bz^{(\ell)}_v$ and $\tilde{\vect{a}}^{h}_{v'v}=\bW^{h}_{\mathrm{a}}\vect{a}_{v'v}$ project road and turn features, $\vect{u}_h$ is learnable, and $\Vert$ concatenates $H_{\mathrm{g}}$ heads. The softmax is over upstream roads $\mathcal{N}^{\mathrm{in}}(v)$ and the self-loop for each destination and head; layer indices on projections and weights are omitted. Eq.~\eqref{eq:gatatt} weighs each upstream road by both road states and the turn between them, so a straight continuation and a sharp turn into $v$ contribute differently. Each layer applies residual normalization, $\bz_v^{\mathrm{res},\ell}=\LN(\bz_v^{(\ell)}+\vect{k}_v^{(\ell)})$, followed by a gated feed-forward update, $\bz_v^{(\ell+1)}=\LN(\bz_v^{\mathrm{res},\ell}+\vect{g}^{(\ell)}\odot\mathrm{FFN}_{\ell}(\bz_v^{\mathrm{res},\ell}))$. A final layer normalization produces the static embedding $\bz_v$; see \appref{app:hyperparameters} for settings.

\subsubsection{Relative Trajectory Features}
\label{sec:method:features}

Each time step $i$ is represented by up to three feature modalities.

(1) \emph{Spatial} (all points): an MLP encodes an observed point's offset from the first observation, $\boldsymbol{\Delta}_i=\bp_i-\bp_{o_1}$, together with its distance and direction, as $[\boldsymbol{\Delta}_i;\ \|\boldsymbol{\Delta}_i\|;\ \sin\theta_i;\ \cos\theta_i]$. A missing point has no position, so another MLP embeds the motion over its gap $g$: the endpoint displacement $\bp_{o_{g+1}}-\bp_{o_g}$, its length, average speed, and heading sine/cosine form $\boldsymbol{\zeta}_g$, combined with the point's relative position $\tau_i=(i-o_g)/(o_{g+1}-o_g)$.

(2) \emph{Temporal} (all points): In local time, day of week with day fraction, hour, minute, and minutes since departure each use a learnable Fourier encoder~\cite{fourierfeat}; an MLP combines the four encodings, followed by layer normalization.

(3) \emph{Road context} (observed points only): following MTrajRec~\cite{mtrajrec}, the roads within a radius $R$ of $\bp_i$ form the candidate set $\Cand_i$, each weighted by $\pi_{i,v}=\exp\big(-\dist(\bp_i,v)^2/\sigma_{\mathrm{o}}^2\big)$, where $\dist(\bp_i,v)$ is the distance from the point to the polyline of the road. The context $\bx^{\mathrm{road}}_i=\MLP\big(\sum_{v\in\Cand_i}\pi_{i,v}\bz_v/\sum_{v\in\Cand_i}\pi_{i,v}\big)$ encodes the weighted mean of the static embeddings $\bz_v$ of the candidates (Sec.~\ref{sec:method:static}).

\subsubsection{Availability-Aware Fusion}
\label{sec:method:fusion}
Missing points lack road context. Let $\bx_i^m$ embed modality $m$, $\mathcal{A}_i$ contain available modalities, and $\bW_m$ project them to a common space. An MLP computes gates $\beta_{i,m}$ from the projected modalities, normalized by a softmax over $\mathcal{A}_i$ only. Fusion adds a residual MLP and an observed/missing embedding:
\begin{gather}
\label{eq:fusion}
\tilde{\bx}_i=\sum\nolimits_{m\in\mathcal{A}_i}\beta_{i,m}\bW_m\bx^{m}_i,\\
\label{eq:fusion2}
\bx_i=\LN\big(\tilde{\bx}_i+\MLP(\tilde{\bx}_i)\big)+\vect{e}^{\mathrm{obs}}_{\ind[i\in\Obs]},
\end{gather}
where $\ind[\cdot]$ is the indicator function. Missing points use gap motion and time, without a road-context placeholder.

\subsection{Trip-Conditioned Road Table}
\label{sec:method:table}
\label{sec:method:dynamic}

This module disambiguates structurally similar roads with the observed trip (C2). Static embeddings describe road attributes and connectivity but not location, making roads in different parts of a city difficult for an ID-free scorer to distinguish. We therefore relate every road to the visible observations and update its representation once per trip. For example, parallel roads can share intrinsic features yet lie on opposite sides of the trip; their observation-relative offsets, complemented by road--trip angles, distinguish them. We represent road $v$ by its start, arc-length midpoint, and end anchors, $\vect{P}_v=(\bp_v^{\mathrm{s}},\bp_v^{\mathrm{m}},\bp_v^{\mathrm{e}})$, and relate them to each observation $j\in\Obs$:
\begin{equation}
\label{eq:relation}
\boldsymbol{\phi}_{v,j}=\Big[\bp^{\mathrm{s}}_v-\bp_j;\ \bp^{\mathrm{m}}_v-\bp_j;\ \bp^{\mathrm{e}}_v-\bp_j;\ \sin\vartheta_{v,j};\ \cos\vartheta_{v,j};\ \tfrac{j-1}{L-1}\Big]\in\R^{9}.
\end{equation}
We encode this relation as $\boldsymbol{\psi}_{v,j}=\MLP_{\phi}(\boldsymbol{\phi}_{v,j})\in\R^{d_r}$. Here $\vartheta_{v,j}$ is the angle from the trip heading, estimated from neighboring observations, to the road's start-to-end direction. Offsets locate the road relative to the trip; the angle captures directional alignment. Let $\vect{t}^{\mathrm{obs}}_j=\bW_x\LN(\bx_j)$ and $\vect{t}^{\mathrm{road}}_v=\bW_z\LN(\bz_v)$. Additive attention pools the relations and updates the road embedding:
\begin{gather}
\label{eq:pool}
\gamma_{v,j}=\softmax_{j\in\Obs}\Big(\boldsymbol{\nu}^{\top}\tanh\big(\boldsymbol{\psi}_{v,j}+\vect{t}^{\mathrm{obs}}_j+\vect{t}^{\mathrm{road}}_v\big)\Big),\\
\label{eq:poolsum}
\bar{\boldsymbol{\psi}}_v=\sum\nolimits_{j\in\Obs}\gamma_{v,j}\big(\boldsymbol{\psi}_{v,j}+\bW_x\LN(\bx_j)\big),\\
\label{eq:table}
\hz_v=\LN\Big(\bz_v+\MLP\big([\bW_z\LN(\bz_v);\ \bar{\boldsymbol{\psi}}_v;\ \bW_z\LN(\bz_v)\odot\bar{\boldsymbol{\psi}}_v]\big)\Big).
\end{gather}
\looseness=-1 Here $\bW_x$ and $\bW_z$ project into the relation space, $\boldsymbol{\nu}$ is learnable, and $\odot$ is element-wise multiplication. Attention emphasizes relevant observations, while the product couples road features with trip relations. The table $\{\hz_v\}_{v\in\V}$ uses only visible observations for all roads.

\emph{Discussion.} Unlike static $\bz_v$, $\hz_v$ describes the road relative to the current trip, so the same road receives different representations across trips. One table serves retrieval (Sec.~\ref{sec:method:retrieval}), road scoring, and ratio estimation (Sec.~\ref{sec:method:prediction}), keeping their road semantics consistent. Attention from roads to observations alone does not provide this information: without the relations, the pooling variant in Sec.~\ref{sec:exp:rq3} performs almost as poorly as a static table.

\subsection{Directional Gap-to-Map Retrieval}
\label{sec:method:retrieval}

\looseness=-1 This module resolves the path ambiguity between two distant observations (C3). Several road sequences can connect the two observations of a gap, and the endpoints alone do not decide among them. Rather than adding generic map context or using the map only for output, \method lets each gap issue its own query, retrieve from the road table the roads that can connect its observations, and summarize them, together with where they lead and where they come from, in one map token passed to the backbone before completion.

\subsubsection{Gap Queries}
\label{sec:method:queries}
A gap $g$ is described by the trajectory tokens of its two observed endpoints, by its gap motion features $\boldsymbol{\zeta}_g$ (Sec.~\ref{sec:method:features}), and by its position and length on the timeline,
\begin{equation}
\label{eq:gapcond}
\vect{c}_g=\MLP\Big(\Big[\bx_{o_g};\ \bx_{o_{g+1}};\ \boldsymbol{\zeta}_g;\ \tfrac{o_g-1}{L-1};\ \tfrac{o_{g+1}-1}{L-1};\ \tfrac{o_{g+1}-o_g}{L-1}\Big]\Big),
\end{equation}
and the trip summary is $\vect{t}^{\mathrm{trip}}=\MLP\big(\frac{1}{L}\sum_i\bx_i\big)$. Each gap issues $\bq_g=(\vect{t}^{\mathrm{trip}}+\vect{c}_g)/\sqrt{2}+\vect{e}$, where $\vect{e}$ is learnable and $1/\sqrt{2}$ controls the scale. Unlike a single trip-level query that mixes candidates from different gaps, $\bq_g$ combines trip context with the endpoints, displacement, and duration that constrain its own feasible paths.

\subsubsection{Directional Map Tokens}
\label{sec:method:maptokens}
We project each road-table entry into the $d_m$-dimensional retrieval space: $\bzr_v=\LN(\bW_{\mathrm{ret}}\LN(\hz_v))$. Each of $H_m$ heads ($d_h=d_m/H_m$) attends over all roads:

\begin{equation}
\label{eq:retrieval}
A^{h}_{g}(v)=\softmax_{v\in\V}\left(
\frac{
(\bW^{h}_{Q}\LN(\bq_{g}))^{\top}\bW^{h}_{K}\bzr_v
}{\sqrt{d_h}}
\right).
\end{equation}

Keys describe the attended roads; values concatenate the roads and their downstream and upstream context:
\begin{gather}
\label{eq:value}
\boldsymbol{\mu}^{h}_{g}=\sum\nolimits_{v\in\V}A^{h}_{g}(v)\,\big[\bW^{h}_{V}\bzr_v;\ \bW^{h}_{V}\boldsymbol{\delta}^{+}_v;\ \bW^{h}_{V}\boldsymbol{\delta}^{-}_v\big],\\
\label{eq:direction}
\boldsymbol{\delta}^{\pm}_v=\MLP_{\delta}\big([\bz_v;\ \vect{n}^{\pm}_v;\ \vect{n}^{\pm}_v-\bz_v;\ \kappa^{\pm}_v]\big).
\end{gather}
Here $\vect{n}^{+}_v$ ($\vect{n}^{-}_v$) averages static embeddings of one-step successors (predecessors). The flag $\kappa_v^{\pm}$ marks an empty neighborhood, whose mean is set to $\bz_v$. The three parts share the attention weights and the value projection but stay in separate channels. Keeping the downstream and upstream reads separate, instead of pooling all neighbors into one undirected summary, preserves the direction of travel: whether an attended road leads toward the next observation or comes from the previous one helps separate feasible paths from infeasible ones. Concatenating and projecting the heads gives $\bmm_g=\LN\big(\bW_O[\boldsymbol{\mu}^1_g\Vert\cdots\Vert\boldsymbol{\mu}^{H_m}_g]\big)\in\R^d$, one map token per gap.

\subsubsection{Retrieval Supervision}
\label{sec:method:mapsup}
Attention over tens of thousands of roads tends to be diffuse, so we supervise the retrieval attention with the roads that the vehicle actually traverses in the gap. For a missing point $i$ in gap $g(i)$ with ground-truth road $y_i$,
\begin{equation}
\label{eq:maploss}
\mathcal{L}_{\mathrm{map}}=\frac{1}{|\Mis|\,\log|\V|}\sum\nolimits_{i\in\Mis}-\log\bar{A}_{g(i)}(y_i),
\end{equation}
where $\bar{A}$ averages the heads. The loss is small when the attention concentrates on the true roads of the gap, and dividing by $\log|\V|$, the loss of uniform attention, makes it comparable across cities. The downstream and upstream reads follow the same attention, so they are not supervised with the roads of later or earlier steps. Ground-truth roads enter map retrieval only through this loss and are never used to construct the map tokens.

\subsection{Map-Augmented Bidirectional Completion}
\label{sec:method:completion}

This module integrates the map evidence and the trajectory context in one bidirectional sequence model, so that every missing point is completed from the observations on both sides of it and from the map tokens of all gaps. We build this sequence model on a pre-trained language model (PLM), which brings sequence-modeling abilities learned from large corpora and needs only light adaptation; PLMs have been shown to recover trajectories well~\cite{plmtrajrec}.

\subsubsection{Prompt, Map, and Trajectory Tokens}
\label{sec:method:tokens}
The backbone reads three types of tokens.
\emph{Prompt tokens}: a text prompt states the task and the output, the sampling intervals of the input and the target timeline, the start and end times of the trip, its duration, and the length of the polyline through its observations (\appref{app:prompt} shows a complete example). The BERT WordPiece tokenizer converts the prompt into $K$ tokens $w_{1:K}$, which are embedded by the frozen word embeddings $\vect{E}(\cdot)$ of the PLM.
\emph{Map tokens}: the $G$ tokens $\bmm_{g}$ of Sec.~\ref{sec:method:maptokens}, one per gap, which are produced directly in the embedding space of the PLM.
\emph{Trajectory tokens}: the $L$ tokens $\bx_i$ of Sec.~\ref{sec:method:traj}. Since they come from a feature space different from that of the word embeddings, a gated residual MLP, $\mathrm{Align}(\cdot)$, first maps every trajectory token into the embedding space of the PLM.
The input sequence concatenates the three types of tokens, and each token receives its learnable type embedding $\boldsymbol{\eta}^{\mathrm{P}}$, $\boldsymbol{\eta}^{\mathrm{M}}$, or $\boldsymbol{\eta}^{\mathrm{T}}$:
\begin{equation}
\label{eq:input}
\vect{H}^{(0)}=[\vect{T}^{\mathrm{P}}+\boldsymbol{\eta}^{\mathrm{P}};\ \vect{T}^{\mathrm{M}}+\boldsymbol{\eta}^{\mathrm{M}};\ \vect{T}^{\mathrm{T}}+\boldsymbol{\eta}^{\mathrm{T}}].
\end{equation}
Here $\vect{T}^{\mathrm{P}}=\vect{E}(w_{1:K})$ stacks prompt embeddings, $\vect{T}^{\mathrm{M}}=(\bmm_1,\ldots,\bmm_G)$ stacks map tokens, and $\vect{T}^{\mathrm{T}}$ stacks $\mathrm{Align}(\bx_i)$ for $i=1,\ldots,L$. The PLM adds its own position embeddings, counting valid tokens only. The prompt carries trip-level context such as the sampling intervals and the duration, the map tokens carry the road evidence of every gap, and the trajectory tokens carry the evidence at every time step.

\subsubsection{Bidirectional Sequence Backbone}
\label{sec:method:backbone}
Recovery completes a sequence whose two ends are known: every missing point lies between two observations, and its road depends on both. We therefore use a bidirectional encoder. All valid tokens attend to each other, so a missing point can draw on the observations before and after it, the prompt, and all map tokens. We complete all time steps in one forward pass without autoregressive decoding, so errors do not accumulate along the trajectory. The backbone is the compact pre-trained BERT-small~\cite{bert,bertsmall}, whose weights are frozen; LoRA~\cite{lora} adapters on its query, key, and value projections adapt it to the heterogeneous prompt, map, and trajectory tokens with few trainable parameters. The output at trajectory token $i$, $\bh_i\in\R^{d}$, is its completed representation.

\subsection{Road Scoring and Training}
\label{sec:method:prediction}

This module performs road classification and moving-ratio estimation in the same road representation space: an ID-free pointer scores all roads of the loaded network against their entries in the trip-conditioned road table, and the moving ratio is estimated on the selected road. All cities share the end-to-end training objective.

\subsubsection{Road Pointer}
\label{sec:method:pointer}
Following the variable-candidate scoring of pointer networks~\cite{pointernet}, we score every road against each completed representation using a factorized multi-head cosine pointer,
\begin{equation}
\label{eq:pointer}
s_{i,v}=\frac{1}{H_p}\sum\nolimits_{h=1}^{H_p}\lambda_h\cos\big(\vect{U}_h\vect{F}\,\LN(\bh_i),\ \vect{U}'_h\vect{F}'\LN(\hz_v)\big),
\end{equation}
where $\vect{F}$ and $\vect{F}'$ are shared low-rank projections, $\vect{U}_h$ and $\vect{U}'_h$ produce $H_p$ heads of width $d_p/H_p$, with $d_p$ the total pointer width. The bounded learnable scales $\lambda_h$ set how sharp the distribution can be.

\subsubsection{Geometric and Observation Priors}
\label{sec:method:priors}
Two parameter-free priors complement the learned score. For a missing point $i$ in gap $g$, we interpolate between its two bracketing observations, $\tilde{\bp}_i=(1-\tau_i)\bp_{o_g}+\tau_i\bp_{o_{g+1}}$, and penalize roads far from this point by $b^{\mathrm{geo}}_{i,v}=-\big(\dist(\tilde{\bp}_i,\vect{P}_v)/\sigma_{\mathrm{g}}\big)^2$. Here $\dist(\tilde{\bp}_i,\vect{P}_v)$ is the distance to the two-segment approximation joining the start, midpoint, and end anchors of road $v$. The scale $\sigma_{\mathrm{g}}$ is loose on purpose: $\tilde{\bp}_i$ only indicates the region of the vehicle, and the learned score decides among the roads in it. For an observed point, $b^{\mathrm{obs}}_{i,v}=\log\max(\pi_{i,v},\varepsilon)$ if $v\in\Cand_i$ and $\log\varepsilon$ otherwise, with a tiny $\varepsilon$, favoring its candidate roads. The observation prior is omitted when the candidate set is empty; both priors are zero where they do not apply. The road probability is
\begin{equation}
\label{eq:roadprob}
\Pr(y_i=v)=\softmax_{v\in\V}\big(s_{i,v}+b^{\mathrm{geo}}_{i,v}+b^{\mathrm{obs}}_{i,v}\big),
\end{equation}
and the recovered road is $\hat{y}_i=\arg\max_{v}\Pr(y_i=v)$.

\subsubsection{Road-Aware Moving Ratio}
\label{sec:method:rate}
A moving ratio is only meaningful with respect to a specific road. We therefore refine a road-agnostic estimate with a residual that depends on a road $v$:
\begin{equation}
\label{eq:rate}
\hat{r}_i(v)=\sigmoid\Big(f_0(\bh_i)+f_1\big([\bh_i;\ \hz_v;\ \vect{a}_v;\ \boldsymbol{\Delta}_{v,i}^{-};\ \boldsymbol{\Delta}_{v,i}^{+};\ \boldsymbol{\xi}_i]\big)\Big),
\end{equation}
where $f_0$ and $f_1$ are MLPs, $\boldsymbol{\Delta}_{v,i}^{\pm}=\vect{P}_v-\bp_{i^{\pm}}$ are the offsets from the nearest observations at or before ($i^{-}$) and at or after ($i^{+}$) step $i$ to the anchors of $v$, and $\boldsymbol{\xi}_i$ collects the gap features and availability flags. The first term estimates the ratio from the completed representation alone; the second corrects it using the road's length, shape, and position, since the same distance past an intersection is a smaller ratio on a long road than on a short one. The last layer of $f_1$ is zero-initialized, so training starts from a road-agnostic estimate. Training conditions on the true road $v=y_i$, on which the label is defined, and inference on the recovered road $v=\hat{y}_i$.

\subsubsection{Training Objective}
\label{sec:method:objective}
Three losses play distinct roles: $\mathcal{L}_{\mathrm{road}}$ trains the pointer to select the true road, $\mathcal{L}_{\mathrm{ratio}}$ trains the ratio head to place the vehicle on it, and $\mathcal{L}_{\mathrm{map}}$ (Eq.~\eqref{eq:maploss}) focuses retrieval on the roads traversed in each gap. We train using
\begin{gather}
\label{eq:roadloss}
\mathcal{L}_{\mathrm{road}}=-\frac{\sum_i\omega_i\log p_i(y_i)}{\sum_i\omega_i},\\
\label{eq:ratioloss}
\mathcal{L}_{\mathrm{ratio}}=\frac{\sum_i\omega_i\,\mathrm{SmoothL1}(\hat{r}_i(y_i),r_i)}{\sum_i\omega_i},\\
\label{eq:loss}
\mathcal{L}=\mathcal{L}_{\mathrm{road}}+\lambda_r\mathcal{L}_{\mathrm{ratio}}+\lambda_m\mathcal{L}_{\mathrm{map}}.
\end{gather}
Here $p_i(v)$ is the road probability in Eq.~\eqref{eq:roadprob}; sums cover valid batch time steps, excluding padding, with $\omega_i=3$ for missing points and 1 for observed points, focusing training on the steps to be recovered. The map loss averages over valid missing points. We use $\lambda_r=10$ and $\lambda_m=0.1$ (\appref{app:hyperparameters}); \appref{app:hyper} reports sensitivity. Road and ratio losses train their heads and the shared road table, and backpropagate through the frozen PLM to LoRA, retrieval, and upstream encoders. The map loss directly supervises retrieval attention and its upstream representations.

\subsubsection{Complexity}
\label{sec:method:complexity}
Static road encoding costs $O(|\V|d_z^2+|\E|d_z)$; it depends only on the road network, so it is computed once per city at inference. Per trip, the road table, map retrieval, and road pointer together cost $O(|\V|L\bar{d}^{\,2})$, where $\bar{d}$ bounds their hidden widths, and PLM costs $O(n^2d+nd^2)$ for $n=K+G+L$ tokens. Every road-dependent cost is thus linear in $|\V|$, while the number of parameters does not depend on $|\V|$. \appref{app:scalability} reports runtime and memory vs. the candidate road set.

%% file: sections/5_experiments.tex
\section{Experiments}
\label{sec:exp}

We answer six research questions.
\textbf{RQ1}: How accurate is \method within a city?
\textbf{RQ2}: How well does \method transfer across cities, and how does it scale with target data?
\textbf{RQ3}: What does each component contribute?
\textbf{RQ4}: How does \method compare in computational efficiency?
\textbf{RQ5}: How scalable is \method?
\textbf{RQ6}: How sensitive is \method to its hyperparameters?

\subsection{Experimental Setup}
\label{sec:exp:setup}

\subsubsection{Datasets}
\label{sec:exp:data}
Dataset statistics (Table~\ref{tab:data}) and preprocessing details are in \appref{app:data}. We use ride-hailing trajectories from Chengdu and Xi'an released by the DiDi GAIA initiative\footnote{\url{https://outreach.didichuxing.com/research/opendata/en/}} and taxi trajectories from Porto\footnote{\url{https://www.kaggle.com/c/pkdd-15-predict-taxi-service-trajectory-i}}, with road networks from OpenStreetMap\footnote{\url{https://www.openstreetmap.org/}}. All three road networks are encoded with the same road and turn attributes (Table~\ref{tab:features}). All cities use HMM map matching~\cite{hmm} to obtain road labels on a strict 15-s timeline. Each retained trajectory has 20--80 points, and trajectories are split 7:2:1 into training, validation, and test sets. A sparse input keeps every 16th, 8th, or 4th point together with the last point, giving keep ratios $\rho\in\{1/16,1/8,1/4\}$, with corresponding sampling intervals of 4, 2, or 1 min, respectively. 

\subsubsection{Protocols}
\label{sec:exp:protocol}
In the single-city setting, models are trained and tested on the same city. In the cross-city few-shot setting, a model trained on the full training set of the source city is adapted on the first 5,000 training trajectories of the target city, selected on its first 5,000 validation trajectories, and evaluated on its full test set; all six ordered city pairs are used. \method adapts the same parameters as in source training, i.e., all modules except the frozen PLM weights. To study data efficiency, we transfer from Chengdu, to Porto and Xi'an and vary the number of target training trajectories $N\in\{0,\text{5k},\text{10k},\text{20k},\text{50k}\}$ using nested training subsets. For $N>0$, model selection uses the same fixed 5k target validation set. For $N=0$, we directly evaluate the checkpoint selected in the source city, without target-city training or checkpoint selection.

\subsubsection{Baselines}
\label{sec:exp:baselines}
\begingroup\hyphenpenalty=4000\doublehyphendemerits=100000\emergencystretch=1em We compare with three groups of baselines (details in \appref{app:baselines}).
(1)~\emph{Free-space trajectory recovery}: linear interpolation~\cite{linear}, MPR~\cite{mpr}, and DHTR~\cite{dhtr}, each followed by HMM map matching~\cite{hmm}, and AttnMove~\cite{attnmove}, which recovers the road segments of missing points and places each point at the center of its segment.
(2)~\emph{Map-matched trajectory recovery}: MTrajRec~\cite{mtrajrec}, RNTrajRec~\cite{rntrajrec}, MM-STGED~\cite{mmstged}, and PLMTrajRec~\cite{plmtrajrec} recover roads and moving ratios directly; the trajectory representation models t2vec~\cite{t2vec} and T3S~\cite{t3s} and the recovery models TERI~\cite{teri} and TrajBERT~\cite{trajbert} are each combined with the same road decoder. For transfer, their ID-bound components are rebuilt for the target city and all other parameters are initialized from the source model.
(3)~\emph{Transferable trajectory models}: TransferTraj~\cite{transfertraj} and UniTraj~\cite{unitraj}, whose coordinate outputs are map-matched by HMM and aligned to the timeline; they are used in the cross-city settings.\par\endgroup

\subsubsection{Metrics}
\label{sec:exp:metrics}
Following prior work~\cite{mtrajrec,rntrajrec,plmtrajrec}, we use five common metrics. For road segment recovery, we adopt Accuracy (Acc), Recall, and Precision (Prec). To assess the recovered positions, we report the mean absolute error (MAE) and root mean square error (RMSE) of the shortest distances along the road network between recovered and true positions. \appref{app:metrics} gives the metric definitions. Tables report Acc, Recall, and Prec in percentages and MAE and RMSE in meters. Improvement in Tables~\ref{tab:main} and~\ref{tab:cross} is relative to the strongest baseline in each column.

\subsubsection{Implementation}
\label{sec:exp:impl}
We train \method with AdamW~\cite{adamw}, batch size 64 for 20 epochs. Training and adaptation settings are detailed in \appref{app:hyperparameters}. \method is trained on one NVIDIA A40 (48\,GB) GPU, and single-city and cross-city results are averaged over three runs with random seeds 1, 42, and 412.

\input{tables/tab_main}
\input{tables/tab_cross}

\subsection{Single-City Recovery (RQ1)}
\label{sec:exp:rq1}

Table~\ref{tab:main} reports single-city results on Xi'an and Porto at $\rho=1/8$, and Table~\ref{tab:main_all} in \appref{app:additional_results} covers all three cities at every sparsity level. Over all settings, \method achieves the best Acc, Recall, Prec, MAE, and RMSE. Relative to the strongest baseline in each setting, \method improves Acc by 4.89\% on average and reduces MAE by 18.67\% on average.
Two trends stand out. First, the relative accuracy gain grows with $\rho$ in every city, \eg from 7.32\% to 8.96\% on Xi'an and from 2.24\% to 5.30\% on Porto, possibly because \method uses every additional observation twice: it adds road--observation relations to the trip-conditioned road table, which helps separate similar roads, and it shortens the gaps that map retrieval must bridge, which narrows the candidate roads of each gap. Second, the relative accuracy gain is largest on Xi'an, which has the lowest label coverage: an ID-based model receives no positive supervision for roads that never appear in its training labels, whereas \method encodes every road through attributes, geometry, and connectivity.

\subsection{Cross-City Transfer (RQ2)}
\label{sec:exp:rq2}

\begin{figure}[t]
  \centering

  \includegraphics[width=\columnwidth]{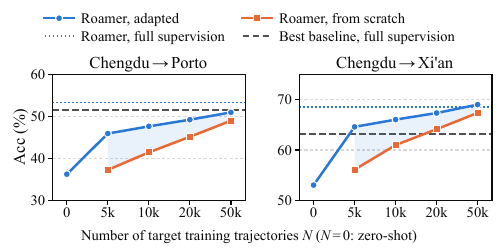}
  \caption{Transfer accuracy vs. target data size.}

  \label{fig:scaling}
  \Description{Two panels show accuracy after transfer from Chengdu to Porto and Xi'an at increasing target training-set sizes. Blue circles show adaptation and orange squares show training from scratch, with horizontal full-supervision references.}
\end{figure}

Table~\ref{tab:cross} compares few-shot transfer with 5,000 target trajectories over all six directions at $\rho=1/8$. \method outperforms every adapted baseline in every direction; relative to the strongest baseline, it improves Acc by 36.32\% on average and reduces MAE by 39.71\% on average. It also leads in Acc and MAE in all 18 direction--sparsity settings (Table~\ref{tab:cross} and Table~\ref{tab:cross_all} in \appref{app:additional_results}), with a mean relative accuracy gain of 34.09\%. Both models adapted to Xi'an, from Chengdu and from Porto, exceed the best baseline trained on the full Xi'an training set. The baselines must relearn ID-bound layers from 5,000 trajectories or incur matching errors.

Figure~\ref{fig:scaling} compares adaptation from Chengdu with training from scratch on the same $N$ target trajectories, with training on the full target training set as fully supervised reference. The shaded area shows the gain from adaptation. In the cross-city zero-shot setting ($N=0$), \method already reaches 36.24\% Acc on Porto and 53.04\% on Xi'an, above every baseline adapted with 5,000 target trajectories (at most 32.71\% and 46.70\%). The Chengdu model helps most when target data are scarce: adaptation improves accuracy over training from scratch by 23.17\% and 15.11\% at $N=5$k but only by 4.06\% and 2.44\% at $N=50$k, where adapted \method reaches 95.61\% of its fully supervised accuracy on Porto and exceeds it on Xi'an.

\input{tables/tab_ablation}

\subsection{Component Analysis (RQ3)}
\label{sec:exp:rq3}
\enlargethispage{0.5\baselineskip}

Table~\ref{tab:ablation} evaluates Roamer's components on Xi'an and after adaptation to Chengdu with 5,000 target trajectories ($\rho=1/8$). The absolute variant uses city-normalized GPS coordinates for observed points, time offsets for missing points; it performs worse than relative trajectory features. The static table drops trip conditioning, while pooling without relations drops road--observation offsets, angles, and timeline positions. These variants cause the largest accuracy drops, supporting the role of trip conditioning and explicit relations in distinguishing similar roads. Removing retrieval drops map tokens and their loss; center-only omits upstream/downstream context; cross-attention replaces gap retrieval with trajectory-to-road attention, without directional channels and retrieval loss. All three variants lower accuracy and increase MAE in both settings. Randomly initialized BERT reduces accuracy by 1.11 and 1.40 percentage points and increases MAE by 5.64\,m and 9.91\,m, favoring pre-trained initialization in these runs. Neither geometric nor observation priors alone match their combination. Removing road conditioning from the ratio head increases MAE by 16.67\,m and 13.92\,m, supporting road-aware position recovery.

\subsection{Additional Study (RQ4--RQ6)}
\label{sec:exp:additional}
\label{sec:exp:rq4}
\label{sec:exp:rq5}
\label{sec:exp:rq6}
Computational efficiency (RQ4), scalability vs. increasing road-set size (RQ5), and hyperparameter sensitivity (RQ6) are reported in \appref{app:efficiency}, \appref{app:scalability}, and \appref{app:hyper}, respectively.

%% file: tables/tab_main.tex
\begin{table}[t]
  \centering
  \caption{Single-city recovery on Xi'an and Porto at $\rho=1/8$. Best results are \textbf{bold}, second-best are \underline{underlined}.}
  \label{tab:main}
  \tabcapskip
  \scriptsize
  \setlength{\tabcolsep}{1.6pt}
  \begin{tabular}{@{}l*{10}{c}@{}}
    \toprule
    & \multicolumn{5}{c}{Xi'an} & \multicolumn{5}{c}{Porto} \\
    \cmidrule(lr){2-6}\cmidrule(l){7-11}
    Method & Acc$\uparrow$ & Recall$\uparrow$ & Prec$\uparrow$ & MAE$\downarrow$ & RMSE$\downarrow$
           & Acc$\uparrow$ & Recall$\uparrow$ & Prec$\uparrow$ & MAE$\downarrow$ & RMSE$\downarrow$ \\
    \midrule
    \input{tables/gen_main_rows_0.125_xp.tex}

\input{tables/gen_main_gain_0.125_xp.tex} 
    \bottomrule
  \end{tabular}
\par\vspace{4.76pt}
\end{table}

%% file: tables/gen_main_rows_0.125_xp.tex
Linear+HMM & 37.40 & 43.42 & 44.55 & 451.52 & 639.90 & 26.37 & 40.44 & 38.31 & 333.55 & 524.86 \\
MPR+HMM & 44.47 & 60.37 & 50.60 & 368.70 & 586.60 & 28.99 & 49.31 & 43.78 & 373.81 & 598.34 \\
DHTR+HMM & 43.69 & 50.92 & 53.77 & 300.05 & 472.21 & 37.38 & 60.60 & 59.49 & 180.26 & 280.31 \\
AttnMove+Rule & 39.81 & 37.08 & 59.45 & 342.36 & 484.16 & 30.75 & 34.74 & 65.10 & 350.80 & 538.91 \\
\cmidrule(l{2pt}){1-11}
T3S+Dec. & 50.66 & 67.64 & 73.45 & 240.51 & 366.07 & 41.88 & 56.74 & 67.78 & 180.39 & 307.26 \\
t2vec+Dec. & 52.26 & 67.42 & 73.41 & 226.92 & 353.69 & 40.23 & 55.73 & 66.82 & 188.60 & 309.31 \\
TERI+Dec. & 51.27 & 66.86 & 73.71 & 236.34 & 361.13 & 39.89 & 55.18 & 67.72 & 194.17 & 310.76 \\
TrajBERT+Dec. & 51.10 & 67.48 & 73.07 & 230.35 & 344.83 & 40.58 & 54.84 & 66.86 & 184.93 & 301.52 \\
MTrajRec & 51.14 & 67.56 & 73.54 & 231.98 & 355.26 & 41.11 & 55.19 & 68.81 & 180.44 & 307.62 \\
RNTrajRec & 55.49 & 69.15 & 75.44 & 216.49 & 321.47 & 48.40 & 60.82 & 71.93 & 146.32 & \underline{227.21} \\
MM-STGED & 60.26 & \underline{72.91} & 80.05 & 187.06 & 323.95 & 48.86 & 61.17 & 70.53 & 142.86 & 239.10 \\
PLMTrajRec & \underline{63.18} & 72.11 & \underline{81.02} & \underline{178.29} & \underline{314.20} & \underline{51.56} & \underline{61.64} & \underline{72.83} & \underline{135.50} & 231.51 \\
\cmidrule(l{2pt}){1-11}
\textbf{\method} & \textbf{68.54} & \textbf{76.68} & \textbf{81.86} & \textbf{132.21} & \textbf{259.90} & \textbf{53.27} & \textbf{63.56} & \textbf{73.49} & \textbf{120.83} & \textbf{200.90} \\

%% file: tables/gen_main_gain_0.125_xp.tex
\textit{Improvement (\%)} & \textit{+8.49} & \textit{+5.17} & \textit{+1.03} & \textit{+25.84} & \textit{+17.28} & \textit{+3.32} & \textit{+3.11} & \textit{+0.91} & \textit{+10.83} & \textit{+11.58} \\

%% file: tables/tab_cross.tex
\begin{table*}[t]
  \centering
  \caption{Cross-city recovery with 5,000 target training trajectories at $\rho=1/8$. Best results are \textbf{bold}, second-best are \underline{underlined}.}
  \label{tab:cross}
  \tabcapskip
  \small
  \setlength{\tabcolsep}{3.6pt}
  \begin{tabular}{@{}l*{12}{c}@{}}
    \toprule
    & \multicolumn{2}{c}{Chengdu$\to$Xi'an} & \multicolumn{2}{c}{Porto$\to$Xi'an} & \multicolumn{2}{c}{Porto$\to$Chengdu} & \multicolumn{2}{c}{Xi'an$\to$Chengdu} & \multicolumn{2}{c}{Chengdu$\to$Porto} & \multicolumn{2}{c}{Xi'an$\to$Porto} \\
    \cmidrule(lr){2-3}\cmidrule(lr){4-5}\cmidrule(lr){6-7}\cmidrule(lr){8-9}\cmidrule(lr){10-11}\cmidrule(l){12-13}
    Method & Acc$\uparrow$ & MAE$\downarrow$ & Acc$\uparrow$ & MAE$\downarrow$ & Acc$\uparrow$ & MAE$\downarrow$ & Acc$\uparrow$ & MAE$\downarrow$ & Acc$\uparrow$ & MAE$\downarrow$ & Acc$\uparrow$ & MAE$\downarrow$ \\
    \midrule
    \input{tables/gen_cross_rows_0.125.tex}

\input{tables/gen_cross_gain_0.125.tex} 
    \bottomrule
  \end{tabular}
\end{table*}

%% file: tables/gen_cross_rows_0.125.tex
UniTraj+HMM & 36.39 & 410.68 & 35.63 & 419.96 & 33.62 & 458.01 & 33.67 & 456.26 & 23.63 & 327.54 & 23.33 & 331.12 \\
TransferTraj+HMM & 40.79 & 344.82 & 41.91 & 321.58 & 43.33 & 360.28 & 42.33 & 365.84 & 25.19 & 301.57 & 24.67 & 304.81 \\
MTrajRec & \underline{46.70} & \underline{287.39} & 43.37 & 318.00 & 43.21 & 346.29 & \underline{43.67} & 343.89 & 31.82 & 290.49 & \underline{30.80} & 308.59 \\
RNTrajRec & 37.88 & 372.73 & \underline{47.76} & \underline{268.06} & \underline{49.51} & \underline{289.30} & 43.11 & \underline{343.14} & \underline{32.71} & \underline{248.29} & 30.25 & \underline{282.02} \\
MM-STGED & 36.75 & 500.70 & 34.83 & 524.09 & 36.58 & 476.01 & 34.53 & 506.47 & 24.79 & 462.90 & 23.46 & 531.58 \\
PLMTrajRec & 23.00 & 782.50 & 28.34 & 696.46 & 17.76 & 712.96 & 17.39 & 1258.28 & 24.98 & 351.28 & 26.73 & 355.26 \\
\cmidrule(l{2pt}){1-13}
\textbf{\method} & \textbf{64.58} & \textbf{152.57} & \textbf{64.41} & \textbf{156.40} & \textbf{60.64} & \textbf{208.84} & \textbf{59.95} & \textbf{210.73} & \textbf{45.91} & \textbf{150.57} & \textbf{44.55} & \textbf{158.07} \\

%% file: tables/gen_cross_gain_0.125.tex
\textit{Improvement (\%)} & \textit{+38.30} & \textit{+46.91} & \textit{+34.87} & \textit{+41.65} & \textit{+22.48} & \textit{+27.81} & \textit{+37.29} & \textit{+38.59} & \textit{+40.35} & \textit{+39.36} & \textit{+44.64} & \textit{+43.95} \\

%% file: tables/tab_ablation.tex
\begin{table}[t]
  \centering
  \caption{Component analysis (X: Xi'an; C: Chengdu).}
  \label{tab:ablation}
  \tabcapskip
  \small
  \setlength{\tabcolsep}{1.4pt}
  \begin{tabular*}{\columnwidth}{@{\extracolsep{\fill}}llcccc@{}}
    \toprule
    \multirow{2}{*}{Component} & \multirow{2}{*}{Variant} & \multicolumn{2}{c}{Xi'an} & \multicolumn{2}{c}{X$\to$C} \\
    \cmidrule(lr){3-4}\cmidrule(l){5-6}
    & & Acc$\uparrow$ & MAE$\downarrow$ & Acc$\uparrow$ & MAE$\downarrow$ \\
    \midrule
    \multicolumn{2}{@{}l}{\textbf{\method (full)}} & \textbf{68.54} & \textbf{132.21} & \textbf{59.95} & \textbf{210.73} \\
    \midrule
    Trajectory & Absolute coordinates & 67.62 & 137.26 & 59.29 & 216.36 \\
    \addlinespace[3pt]
    Road table & Static & 65.03 & 149.32 & 53.26 & 251.45 \\
    & Pool w/o relations & 65.21 & 149.52 & 53.65 & 249.98 \\
    \addlinespace[3pt]
    Map retrieval & None & 67.51 & 136.35 & 58.60 & 221.34 \\
    & Center only & 68.03 & 133.65 & 59.14 & 215.26 \\
    & Cross-attention & 67.81 & 138.73 & 59.30 & 216.63 \\
    \addlinespace[3pt]
    PLM & Randomly initialized BERT & 67.43 & 137.85 & 58.55 & 220.64 \\
    \addlinespace[3pt]
    Priors & None & 67.94 & 134.17 & 59.10 & 217.24 \\
    & Geometric only & 68.31 & 133.19 & 59.22 & 215.74 \\
    & Observation only & 68.04 & 133.48 & 59.60 & 214.08 \\
    \addlinespace[3pt]
    Moving ratio & Road-agnostic & 68.36 & 148.88 & 59.47 & 224.65 \\
    \bottomrule
  \end{tabular*}
\par\vspace{4.76pt}
\end{table}

%% file: sections/6_conclusion.tex
\section{Conclusion}
\label{sec:conclusion}

\looseness=-1 We studied cross-city road-level trajectory recovery, where source and target cities have non-corresponding road IDs and labeled target trajectories are scarce or absent, and proposed \method, a road-set-adaptive framework whose parameter shapes are independent of the city road set. ID-free road scoring lets \method score roads in any city with shared parameters, a trip-conditioned road table distinguishes similar roads by their relation to the trip, and directional gap-to-map retrieval brings map evidence into bidirectional completion. Experiments across three cities show accurate recovery and effective cross-city adaptation at competitive computational cost.

%% file: sections/appendix.tex
\renewcommand{\dbltopfraction}{0.95}
\renewcommand{\textfraction}{0.05}
\setcounter{dbltopnumber}{2}

\input{tables/tab_data}

\vspace{-\intextsep}
\begin{table}[H]
  \centering
  \caption{Road attributes and turn attributes.}
  \label{tab:features}
  \tabcapskip
  \footnotesize
  \begin{tabular}{@{}>{\raggedright\arraybackslash}p{0.18\columnwidth}>{\raggedright\arraybackslash}p{0.78\columnwidth}@{}}
    \toprule
    Group & Components \\
    \midrule
    Road (26) & road class one-hot (10: motorway, trunk, primary, secondary, tertiary, residential, living street, service, unclassified, unknown); lanes, speed limit, log length (each scaled, with a missing flag); one-way; tunnel; bridge; roundabout; bearing (sin, cos); curvature; in-degree; out-degree; geometry-missing flag \\
    \addlinespace[2pt]
    Turn (9) & turn angle (sin, cos, $|\cdot|/\pi$); straight ($\le30^\circ$), left, right, U-turn ($\ge150^\circ$); geometry-missing flag; self-loop flag \\
    \bottomrule
  \end{tabular}

\end{table}

\vspace{-\intextsep}

\section{Datasets and Data Processing}
\label{app:data}

Table~\ref{tab:data} summarizes the three datasets, which share the same preprocessing pipeline. We split raw trajectories at observation gaps exceeding 15\,s and resample each piece on a 15-s timeline anchored at its first timestamp. HMM map matching~\cite{hmm} uses a 50\,m candidate radius, emission scale $\sigma_{\mathrm{HMM}}=5$\,m, and transition scale $\beta_{\mathrm{HMM}}=2$\,m. We further split trajectories whenever matching restarts or transitions between consecutive road labels are infeasible. Within each valid piece, labels advance linearly in time along directed shortest paths between matched positions, while GPS inputs are interpolated independently from raw observations. We retain trajectories with 20--80 points, length $\ge200$\,m, GPS speed $\le40$\,m/s, and acceleration magnitude $\le3$\,m/s$^2$. Matching errors must have a maximum $\le50$\,m and a 95th percentile $\le35$\,m, with no two consecutive errors exceeding 40\,m. Local filters additionally remove stationary, jitter, and matching-excursion anomalies. We split the retained trajectories chronologically into training, validation, and test sets in a 7:2:1 ratio. Within each split, we construct sparse inputs by retaining every 16th, 8th, or 4th point starting from the first, together with the last point, ensuring that every missing point lies between two observations. Table~\ref{tab:features} lists road and turn attributes. Planar coordinates use the UTM zone of the road-network center, with the origin at the road-network bounding-box center. This origin does not affect the coordinate differences used by \method.

\section{Baselines}
\label{app:baselines}

\begingroup\hyphenpenalty=4000\doublehyphendemerits=100000\emergencystretch=1em All baselines use their authors' implementations with the following recovery adaptations. \mbox{\emph{Linear+HMM}}~\cite{linear,hmm}, \mbox{\emph{MPR+HMM}}~\cite{mpr}, and \mbox{\emph{DHTR+HMM}}~\cite{dhtr} recover coordinates by linear interpolation, historical popular routes, and sequence-to-sequence prediction with Kalman calibration, respectively; HMM converts them to roads and moving ratios. \mbox{\emph{AttnMove+Rule}}~\cite{attnmove} recovers missing roads with attention and uses segment midpoints as positions. \emph{\mbox{t2vec}+\allowbreak Decoder}~\cite{t2vec}, \emph{\mbox{T3S}+\allowbreak Decoder}~\cite{t3s}, \emph{\mbox{TERI}+\allowbreak Decoder}~\cite{teri}, and \emph{\mbox{TrajBERT}+\allowbreak Decoder}~\cite{trajbert} attach the same road-and-ratio decoder to their respective trajectory encoders. \mbox{\emph{MTrajRec}}~\cite{mtrajrec} directly recovers roads and ratios with a multi-task sequence-to-sequence model; \mbox{\emph{RNTrajRec}}~\cite{rntrajrec} combines road-network representations with a spatio-temporal Transformer. \mbox{\emph{MM-STGED}}~\cite{mmstged} models micro- and macro-level spatio-temporal graphs. \mbox{\emph{PLMTrajRec}}~\cite{plmtrajrec} adapts a pre-trained language model, jointly training its single-city model on all three keep ratios. \mbox{\emph{TransferTraj+HMM}}~\cite{transfertraj} uses spatial, temporal, POI, and road-network inputs, with source-city training and target-city adaptation. \mbox{\emph{UniTraj+HMM}}~\cite{unitraj} retains its official coordinate tokenizer and rotary Transformer, taking interpolated observations as input and predicting residual GPS offsets. HMM converts both methods' coordinate outputs to roads and ratios.

For cross-city adaptation, ID-bound embeddings and output layers are rebuilt for the target road network; transferable parameters are initialized from the source model. Each baseline uses 5,000 target training trajectories and 5,000 target validation trajectories for adaptation and model selection. Outputs share the recovery timeline and metrics (\appref{app:metrics}); results average three runs with seeds 1, 42, and 412.\par\endgroup

\section{Implementation Details}
\label{app:impl}

\subsection{Hyperparameters}
\label{app:hyperparameters}
\method uses the same hyperparameters in all cities and is implemented with PyTorch 2.4, Transformers 5.3, and PEFT 0.19. Trajectory tokens and the spatial/temporal MLPs have width 512, with candidate radius $R=50$\,m and $\sigma_{\mathrm{o}}=15$\,m. The road encoder takes the attributes in Table~\ref{tab:features}, using two cross layers, a 128-unit deep branch, and two four-head graph attention layers with $d_z=256$. Its feed-forward gate starts at 0.01 and is bounded by 0.1. Road relations have width $d_r=32$ and are computed in chunks of 1,024 roads. Retrieval uses one map token per gap, four 64-dimensional heads ($d_m=256$), and dropout 0.1.

The frozen BERT-small has four layers, hidden size 512, eight heads, and feed-forward size 2,048. Query, key, and value projections use LoRA with rank 16, $\alpha_{\mathrm{LoRA}}=32$, and dropout 0.01; the aligner has hidden size 1,024. The pointer uses rank 128 and four 64-dimensional heads ($d_p=256$), with $\lambda_h\in[1,30]$ initialized to 10, $\sigma_{\mathrm{g}}=600$\,m, and $\varepsilon=10^{-10}$.

We set $\lambda_r=10$, $\lambda_m=0.1$, and loss weights of 3 and 1 for missing and observed points. Training uses AdamW~\cite{adamw} with learning rate $10^{-4}$, weight decay $10^{-2}$, cosine decay to 10\% of the initial rate, and no warm-up. We train for 20 epochs in bf16 with effective batch size 64 (two accumulated batches of 32), selecting checkpoints by validation accuracy on missing points. Adaptation and training from scratch on $N$ target trajectories also run for 20 epochs with the same optimizer and schedule.

\subsection{Evaluation Metrics}
\label{app:metrics}
All metrics are computed over all time steps of all test trips, observed and missing, and pooled over the test set $\Data$. For a test trip with $L$ time steps, $(y_i,r_i)$ are the true road and moving ratio at step $i$ (Definition~\ref{def:traj}) and $(\hat{y}_i,\hat{r}_i)$ are the recovered ones. Below, $\sum_{\Data}$ sums over the test trips, so $\sum_{\Data}L$ is the total number of time steps.
\emph{Accuracy} is the fraction of steps with correct road recovery:
\begin{equation}
\mathrm{Acc}=\frac{\sum_{\Data}\sum_{i=1}^{L}\ind[\hat{y}_i=y_i]}{\sum_{\Data}L}.
\end{equation}
\emph{Recall and precision} compare road sequences. Let $S$ and $\hat{S}$ be the true and recovered road sequences of a trip after consecutive duplicates are merged, and $\mathrm{LCS}(S,\hat{S})$ their longest common subsequence; then
\begin{equation}
\mathrm{Recall}=\frac{\sum_{\Data}|\mathrm{LCS}(S,\hat{S})|}{\sum_{\Data}|S|},\qquad
\mathrm{Prec}=\frac{\sum_{\Data}|\mathrm{LCS}(S,\hat{S})|}{\sum_{\Data}|\hat{S}|}.
\end{equation}
\emph{MAE and RMSE} measure position errors in meters. Let $\dist_i$ denote the shortest distance along the road network between the recovered and true positions at step $i$. Then
\begin{equation}
\mathrm{MAE}=\frac{\sum_{\Data}\sum_{i=1}^{L}\dist_i}{\sum_{\Data}L},\qquad
\mathrm{RMSE}=\sqrt{\frac{\sum_{\Data}\sum_{i=1}^{L}\dist_i^2}{\sum_{\Data}L}}.
\end{equation}

\subsection{Prompt Example}
\label{app:prompt}
For a Chengdu test trajectory at $\rho=1/8$, the prompt is:

\smallskip\noindent
\begingroup\setlength{\fboxsep}{6pt}
\colorbox{black!5}{\begin{minipage}{\dimexpr\columnwidth-2\fboxsep-2pt\relax}
\small\ttfamily\raggedright
Task: Sparse trajectory recovery. Target: Output the road segment and movement ratio for each point in the trajectory. Content: The sparse trajectory is sampled every 120 seconds and aims to recover trajectory every 15 seconds. The trajectory started at 11:10 on Thursday and ended at 11:21 on Thursday. Total time cost: 11 minutes 0 seconds. Total space transfer distance: 4.13 kilometers.
\end{minipage}}
\endgroup

\section{Computational Efficiency}
\label{app:efficiency}

\input{tables/tab_efficiency}

Table~\ref{tab:efficiency} shows that \method uses 37.31M parameters, independent of road-network size and fewer than RNTrajRec and PLMTrajRec in all three cities. On Chengdu, training takes 65.41 minutes per epoch and inference takes 5.74 minutes over the test set, both faster than MTrajRec, RNTrajRec, and MM-STGED but slower than PLMTrajRec. These results indicate Roamer's competitive computational efficiency with city-independent parameterization.

\section{Scalability}
\label{app:scalability}

We test nested Porto road sets (5,000/10,000/20,000/34,212 roads, ordered by distance to the center) on 1,024 shared trajectories within the smallest set ($\rho=1/8$). With batch size 32 and otherwise unchanged inference settings, three passes measure median time and maximum peak allocated GPU memory, including loading, transfer, and decoding but excluding model loading and preprocessing.

\begin{figure}[t]
  \centering

  \includegraphics[width=0.90\columnwidth,trim=0 8 0 0,clip]{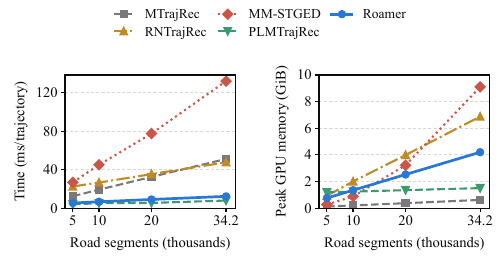}
  \caption{Inference cost vs. road-set size on Porto.}

  \label{fig:scalability}
  \Description{Two line charts compare five methods on four nested Porto road networks. Roamer has the second-lowest inference time at every scale. Its time and memory increase approximately linearly. PLMTrajRec is fastest throughout, while MTrajRec uses the least memory at every scale.}
\end{figure}

Figure~\ref{fig:scalability} shows approximately linear growth in \method's inference time and memory as the candidate road set expands, with a fixed parameter count. It remains faster than MTrajRec, RNTrajRec, and MM-STGED across the tested sizes. Peak GPU memory reaches 4.20 GiB on the full road set, below RNTrajRec and MM-STGED but above MTrajRec and PLMTrajRec. These results support Roamer's computational robustness and scalability over the evaluated range.

\input{tables/tab_main_all}
\input{tables/tab_cross_all}

\section{Hyperparameter Sensitivity}
\label{app:hyper}

\begin{figure}[H]
  \centering

  \includegraphics[width=\columnwidth]{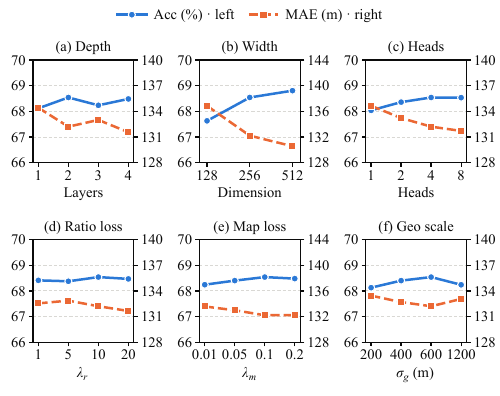}
  \caption{Hyperparameter sensitivity on Xi'an ($\rho=1/8$).}

  \label{fig:hyper}
  \Description{Six dual-axis charts arranged in two rows of three show accuracy and mean absolute error while varying graph depth, embedding width, retrieval heads, ratio loss weight, map loss weight, and geometric prior scale. All horizontal tick labels are unrotated.}
\end{figure}

Figure~\ref{fig:hyper} evaluates six hyperparameters on Xi'an ($\rho=1/8$).

 \looseness=-1 Deeper graph encoders offer no consistent accuracy gain; two layers capture multi-hop topology while limiting propagation cost. Increasing width from 256 to 512 raises Acc from 68.54\% to 68.81\%, but increases per-road computation, so we retain 256. Four and eight retrieval heads yield nearly identical Acc (68.54\% and 68.53\%); four heads preserve multiple attention distributions with 64 dimensions per head. Increasing $\lambda_r$ from 10 to 20 lowers MAE from 132.21 to 131.66\,m but reduces Acc from 68.54\% to 68.47\%, motivating $\lambda_r=10$ to balance road identification and within-road position. Across map-loss weights, Acc varies within 68.24\%--68.54\%; we use $\lambda_m=0.1$ to keep retrieval supervision auxiliary to the final recovery objectives. The geometric-prior scale controls deviations from straight-line interpolation: smaller scales strengthen the distance penalty quadratically, while larger scales weaken locality (Sec.~\ref{sec:method:priors}). Tested scales yield 68.13\%--68.54\% Acc; $\sigma_{\mathrm{g}}=600$\,m retains a preference for nearby roads without forcing trajectories to follow the interpolated line.

\section{Additional Recovery Results}
\label{app:additional_results}
\begingroup\emergencystretch=1em Table~\ref{tab:main_all} reports single-city results of all three cities at $\rho\in\{1/16,1/8,1/4\}$. Table~\ref{tab:cross_all} reports cross-city results at $\rho\in\{1/16,1/4\}$ in the same layout as Table~\ref{tab:cross}.\par\endgroup

%% file: tables/tab_data.tex
\begin{table}[H]
  \centering
  \caption{Dataset statistics.}
  \label{tab:data}
  \tabcapskip
  \footnotesize
  \setlength{\tabcolsep}{3pt}
  \begin{tabular}{@{}lccc@{}}
    \toprule
    & Xi'an & Chengdu & Porto \\
    \midrule
    Sampling interval & \multicolumn{3}{c}{15\,s (dense);\ 1, 2, 4\,min (sparse)} \\
    Trajectories & 134,283 & 493,056 & 438,570 \\
    Road segments & 19,705 & 10,729 & 34,212 \\
    Training label coverage & 39.11\% & 70.11\% & 54.38\% \\
    Latitude range & [34.197, 34.289] & [30.655, 30.727] & [41.126, 41.198] \\
    Longitude range & [108.906, 109.015] & [104.043, 104.129] & [$-$8.697, $-$8.547] \\
    \bottomrule
  \end{tabular}

\end{table}

%% file: tables/tab_efficiency.tex
\begin{table}[!ht]
  \centering
  \caption{Computational efficiency.}
  \label{tab:efficiency}
  \tabcapskip
  \footnotesize
  \setlength{\tabcolsep}{3.2pt}
  \begin{tabular}{@{}lccccc@{}}
    \toprule
    & \multicolumn{3}{c}{Param (M)} & \multicolumn{2}{c}{Chengdu, $\rho=1/8$} \\
    \cmidrule(lr){2-4}\cmidrule(l){5-6}
    Method & \makecell[c]{Chengdu\\(10.7k)} & \makecell[c]{Xi'an\\(19.7k)} & \makecell[c]{Porto\\(34.2k)} & \makecell[c]{Train\\(min/epoch)} & \makecell[c]{Infer\\(min)} \\
    \midrule
    MTrajRec & 12.56 & 16.03 & 25.35 & 265.63 & 51.20 \\
    RNTrajRec & 46.75 & 86.32 & 72.28 & 97.41 & 14.28 \\
    MM-STGED & 14.33 & 20.08 & 29.38 & 348.49 & 40.21 \\
    PLMTrajRec & 53.48 & 62.68 & 77.55 & 38.28 & 3.88 \\
    \method & 37.31 & 37.31 & 37.31 & 65.41 & 5.74 \\
    \bottomrule
  \end{tabular}

\end{table}

%% file: tables/tab_main_all.tex
\begin{table*}[t]
  \centering
  \caption{Single-city recovery of all three cities at $\rho\in\{1/16,1/8,1/4\}$. Best results are \textbf{bold}, second-best are \underline{underlined}.}
  \label{tab:main_all}
  \tabcapskip
  \scriptsize
  \setlength{\tabcolsep}{2.3pt}
  \begin{tabular}{@{}cl*{15}{c}@{}}
    \toprule
    & & \multicolumn{5}{c}{Xi'an} & \multicolumn{5}{c}{Chengdu} & \multicolumn{5}{c}{Porto} \\
    \cmidrule(lr){3-7}\cmidrule(lr){8-12}\cmidrule(l){13-17}
    & Method & Acc$\uparrow$ & Recall$\uparrow$ & Prec$\uparrow$ & MAE$\downarrow$ & RMSE$\downarrow$
           & Acc$\uparrow$ & Recall$\uparrow$ & Prec$\uparrow$ & MAE$\downarrow$ & RMSE$\downarrow$
           & Acc$\uparrow$ & Recall$\uparrow$ & Prec$\uparrow$ & MAE$\downarrow$ & RMSE$\downarrow$ \\
    \midrule
    \input{tables/gen_main_rows_all.tex} 
    \bottomrule
  \end{tabular}

\end{table*}

%% file: tables/gen_main_rows_all.tex
\multirow{13}{*}{\rotatebox{90}{$\rho=1/16$}} & Linear+HMM & 21.32 & 27.31 & 28.83 & 637.88 & 787.42 & 23.76 & 36.16 & 32.00 & 578.62 & 779.74 & 13.79 & 25.73 & 23.93 & 496.20 & 677.81 \\
 & MPR+HMM & 31.49 & 55.80 & 45.84 & 491.54 & 696.17 & 29.81 & 55.86 & 45.48 & 508.68 & 724.50 & 16.62 & 39.55 & 33.63 & 573.77 & 809.82 \\
 & DHTR+HMM & 25.98 & 34.11 & 36.88 & 477.64 & 648.20 & 28.23 & 43.22 & 43.76 & 481.75 & 708.02 & 22.80 & 49.02 & 50.94 & 303.11 & 439.16 \\
 & AttnMove+Rule & 25.75 & 23.57 & 60.75 & 582.67 & 774.38 & 32.47 & 46.15 & 58.57 & 450.51 & 634.64 & 19.18 & 24.37 & 57.64 & 611.38 & 905.22 \\
\cmidrule(l{2pt}){2-17}
 & T3S+Decoder & 41.40 & 60.80 & 70.49 & 311.02 & 444.79 & 45.65 & 59.73 & 77.34 & 322.50 & 497.92 & 30.72 & 47.28 & 64.98 & 272.88 & 417.56 \\
 & t2vec+Decoder & 41.30 & 58.83 & 71.23 & 309.35 & 443.49 & 44.99 & 59.03 & 76.82 & 327.64 & 502.04 & 29.81 & 45.65 & 63.79 & 280.02 & 421.44 \\
 & TERI+Decoder & 41.59 & 60.77 & 72.07 & 309.94 & 448.23 & 44.39 & 57.57 & 76.96 & 341.96 & 510.04 & 28.53 & 44.60 & 63.68 & 301.07 & 449.91 \\
 & TrajBERT+Decoder & 40.46 & 59.23 & 70.12 & 318.27 & 440.79 & 45.60 & 59.38 & 76.45 & 329.92 & 498.54 & 29.53 & 44.98 & 63.83 & 283.82 & 421.20 \\
 & MTrajRec & 40.82 & 59.50 & 71.26 & 313.14 & 444.33 & 44.29 & 58.75 & 75.16 & 330.46 & 500.49 & 29.94 & 45.07 & 65.23 & 274.47 & 417.59 \\
 & RNTrajRec & 45.03 & 60.34 & 72.29 & 272.01 & \underline{387.35} & 47.03 & 60.03 & 75.54 & 304.43 & 455.12 & 35.87 & 50.25 & 68.20 & 219.94 & \underline{331.14} \\
 & MM-STGED & 49.67 & \underline{65.18} & 78.78 & 256.44 & 396.86 & 49.92 & \underline{63.11} & 80.74 & 284.27 & 448.27 & 36.22 & 51.04 & 69.08 & 228.55 & 353.10 \\
 & PLMTrajRec & \underline{52.54} & 63.28 & \underline{79.99} & \underline{248.11} & 406.70 & \underline{52.85} & 63.02 & \underline{82.11} & \underline{271.55} & \underline{442.37} & \underline{39.16} & \underline{51.34} & \underline{71.09} & \underline{215.91} & 347.15 \\
\cmidrule(l{2pt}){2-17}
 & \textbf{\method} & \textbf{56.38} & \textbf{66.87} & \textbf{80.80} & \textbf{203.49} & \textbf{335.26} & \textbf{53.84} & \textbf{64.48} & \textbf{83.03} & \textbf{251.16} & \textbf{419.59} & \textbf{40.04} & \textbf{51.99} & \textbf{72.08} & \textbf{198.66} & \textbf{302.95} \\
\midrule
\multirow{13}{*}{\rotatebox{90}{$\rho=1/8$}} & Linear+HMM & 37.40 & 43.42 & 44.55 & 451.52 & 639.90 & 42.72 & 54.13 & 49.94 & 399.50 & 647.35 & 26.37 & 40.44 & 38.31 & 333.55 & 524.86 \\
 & MPR+HMM & 44.47 & 60.37 & 50.60 & 368.70 & 586.60 & 45.97 & 64.56 & 54.19 & 352.44 & 581.55 & 28.99 & 49.31 & 43.78 & 373.81 & 598.34 \\
 & DHTR+HMM & 43.69 & 50.92 & 53.77 & 300.05 & 472.21 & 47.28 & 61.39 & 62.04 & 308.68 & 548.59 & 37.38 & 60.60 & 59.49 & 180.26 & 280.31 \\
 & AttnMove+Rule & 39.81 & 37.08 & 59.45 & 342.36 & 484.16 & 47.64 & 56.72 & 58.79 & 279.63 & 426.61 & 30.75 & 34.74 & 65.10 & 350.80 & 538.91 \\
\cmidrule(l{2pt}){2-17}
 & T3S+Decoder & 50.66 & 67.64 & 73.45 & 240.51 & 366.07 & 58.01 & 70.74 & 81.45 & 232.17 & 402.54 & 41.88 & 56.74 & 67.78 & 180.39 & 307.26 \\
 & t2vec+Decoder & 52.26 & 67.42 & 73.41 & 226.92 & 353.69 & 56.40 & 69.92 & 80.80 & 243.55 & 405.03 & 40.23 & 55.73 & 66.82 & 188.60 & 309.31 \\
 & TERI+Decoder & 51.27 & 66.86 & 73.71 & 236.34 & 361.13 & 56.66 & 69.54 & 81.53 & 237.65 & 401.64 & 39.89 & 55.18 & 67.72 & 194.17 & 310.76 \\
 & TrajBERT+Decoder & 51.10 & 67.48 & 73.07 & 230.35 & 344.83 & 57.16 & 70.55 & 81.53 & 237.53 & 403.46 & 40.58 & 54.84 & 66.86 & 184.93 & 301.52 \\
 & MTrajRec & 51.14 & 67.56 & 73.54 & 231.98 & 355.26 & 57.24 & 70.09 & 80.57 & 230.61 & 400.68 & 41.11 & 55.19 & 68.81 & 180.44 & 307.62 \\
 & RNTrajRec & 55.49 & 69.15 & 75.44 & 216.49 & 321.47 & 61.41 & 72.59 & 82.66 & 217.62 & 356.73 & 48.40 & 60.82 & 71.93 & 146.32 & \underline{227.21} \\
 & MM-STGED & 60.26 & \underline{72.91} & 80.05 & 187.06 & 323.95 & 63.47 & 74.51 & 84.92 & 192.97 & 355.57 & 48.86 & 61.17 & 70.53 & 142.86 & 239.10 \\
 & PLMTrajRec & \underline{63.18} & 72.11 & \underline{81.02} & \underline{178.29} & \underline{314.20} & \underline{66.72} & \underline{74.91} & \underline{86.07} & \underline{179.26} & \underline{340.92} & \underline{51.56} & \underline{61.64} & \underline{72.83} & \underline{135.50} & 231.51 \\
\cmidrule(l{2pt}){2-17}
 & \textbf{\method} & \textbf{68.54} & \textbf{76.68} & \textbf{81.86} & \textbf{132.21} & \textbf{259.90} & \textbf{68.42} & \textbf{76.82} & \textbf{86.57} & \textbf{153.98} & \textbf{313.95} & \textbf{53.27} & \textbf{63.56} & \textbf{73.49} & \textbf{120.83} & \textbf{200.90} \\
\midrule
\multirow{13}{*}{\rotatebox{90}{$\rho=1/4$}} & Linear+HMM & 57.75 & 59.33 & 61.21 & 272.55 & 485.62 & 67.15 & 72.24 & 70.77 & 208.57 & 466.78 & 46.59 & 58.04 & 56.61 & 191.99 & 382.87 \\
 & MPR+HMM & 57.99 & 66.58 & 57.60 & 265.10 & 495.31 & 63.10 & 71.98 & 63.61 & 236.14 & 485.02 & 45.84 & 58.99 & 54.98 & 237.39 & 458.52 \\
 & DHTR+HMM & 63.65 & 67.17 & 69.42 & 171.57 & 345.03 & 68.67 & 76.46 & 76.47 & 169.21 & 394.34 & 55.80 & 68.14 & 67.67 & 105.83 & 196.51 \\
 & AttnMove+Rule & 58.90 & 54.13 & 71.36 & 195.05 & 324.62 & 65.89 & 69.12 & 71.65 & 159.17 & \underline{290.38} & 48.84 & 50.36 & 74.89 & 184.65 & 315.33 \\
\cmidrule(l{2pt}){2-17}
 & T3S+Decoder & 62.39 & 74.96 & 74.27 & 174.45 & 302.83 & 70.06 & 77.15 & 83.46 & 160.17 & 338.28 & 55.59 & 65.67 & 70.62 & 120.72 & 222.75 \\
 & t2vec+Decoder & 62.83 & 74.07 & 74.88 & 171.10 & 300.36 & 68.62 & 77.64 & 82.36 & 168.71 & 345.22 & 52.87 & 63.56 & 68.97 & 126.35 & 236.98 \\
 & TERI+Decoder & 61.91 & 71.92 & 73.97 & 171.70 & 303.11 & 70.16 & 77.83 & 84.02 & 169.92 & 346.72 & 54.21 & 64.46 & 69.79 & 121.43 & 224.84 \\
 & TrajBERT+Decoder & 61.09 & 73.48 & 73.99 & 176.15 & 304.37 & 70.92 & 78.01 & 83.43 & 167.42 & 349.52 & 53.20 & 63.43 & 69.18 & 124.34 & 236.05 \\
 & MTrajRec & 61.38 & 73.33 & 74.45 & 175.33 & 301.79 & 70.19 & 77.80 & 82.59 & 166.53 & 349.86 & 53.51 & 64.41 & 71.16 & 122.17 & 243.69 \\
 & RNTrajRec & 64.78 & 75.11 & 77.13 & 182.40 & 286.16 & 75.03 & 80.97 & 84.97 & 171.66 & 305.62 & 61.50 & 69.84 & 74.02 & 106.77 & 183.54 \\
 & MM-STGED & 70.68 & \underline{78.87} & 81.02 & \underline{135.44} & \underline{265.79} & 75.77 & 81.51 & 85.82 & 133.57 & 302.61 & 62.63 & 70.16 & 73.76 & 91.16 & \underline{173.12} \\
 & PLMTrajRec & \underline{71.68} & 77.63 & \underline{81.88} & 142.70 & 269.22 & \underline{78.12} & \underline{81.79} & \underline{87.56} & \underline{125.87} & 292.30 & \underline{64.47} & \underline{70.38} & \underline{75.71} & \underline{88.50} & 174.37 \\
\cmidrule(l{2pt}){2-17}
 & \textbf{\method} & \textbf{78.10} & \textbf{82.82} & \textbf{83.66} & \textbf{88.62} & \textbf{216.12} & \textbf{81.25} & \textbf{84.57} & \textbf{88.69} & \textbf{90.01} & \textbf{248.99} & \textbf{67.89} & \textbf{73.54} & \textbf{77.62} & \textbf{70.13} & \textbf{140.82} \\

%% file: tables/tab_cross_all.tex
\begin{table*}[t]
  \centering
  \caption{Cross-city recovery with 5,000 target training trajectories at $\rho\in\{1/16,1/4\}$. Best results are \textbf{bold}, second-best are \underline{underlined}.}
  \label{tab:cross_all}
  \tabcapskip
  \small
  \setlength{\tabcolsep}{3.0pt}
  \begin{tabular}{@{}cl*{12}{c}@{}}
    \toprule
    & & \multicolumn{2}{c}{Chengdu$\to$Xi'an} & \multicolumn{2}{c}{Porto$\to$Xi'an} & \multicolumn{2}{c}{Porto$\to$Chengdu} & \multicolumn{2}{c}{Xi'an$\to$Chengdu} & \multicolumn{2}{c}{Chengdu$\to$Porto} & \multicolumn{2}{c}{Xi'an$\to$Porto} \\
    \cmidrule(lr){3-4}\cmidrule(lr){5-6}\cmidrule(lr){7-8}\cmidrule(lr){9-10}\cmidrule(lr){11-12}\cmidrule(l){13-14}
    & Method & Acc$\uparrow$ & MAE$\downarrow$ & Acc$\uparrow$ & MAE$\downarrow$ & Acc$\uparrow$ & MAE$\downarrow$ & Acc$\uparrow$ & MAE$\downarrow$ & Acc$\uparrow$ & MAE$\downarrow$ & Acc$\uparrow$ & MAE$\downarrow$ \\
    \midrule
    \input{tables/gen_cross_rows_other.tex} 
    \bottomrule
  \end{tabular}

\par\vspace{4.76pt}
\end{table*}

%% file: tables/gen_cross_rows_other.tex
\multirow{7}{*}{\rotatebox{90}{$\rho=1/16$}} & UniTraj+HMM & 20.66 & 579.41 & 20.30 & 585.45 & 18.80 & 598.62 & 18.52 & 602.06 & 13.51 & 480.61 & 13.37 & 482.63 \\
 & TransferTraj+HMM & 24.67 & 485.61 & 25.84 & 483.50 & 23.25 & 531.88 & 23.48 & 529.49 & 14.50 & 451.32 & 13.32 & 455.11 \\
 & MTrajRec & \underline{37.15} & \underline{376.81} & \underline{35.72} & \underline{393.05} & 30.46 & 481.10 & \underline{29.96} & \underline{494.81} & \underline{23.32} & 393.26 & \underline{22.02} & \underline{427.06} \\
 & RNTrajRec & 35.01 & 384.77 & 28.66 & 520.05 & \underline{33.16} & \underline{442.51} & 26.29 & 554.40 & 22.20 & \underline{389.98} & 19.00 & 459.47 \\
 & MM-STGED & 26.66 & 603.94 & 26.09 & 629.39 & 24.43 & 600.82 & 23.49 & 632.04 & 16.35 & 582.84 & 15.89 & 625.29 \\
 & PLMTrajRec & 18.51 & 812.12 & 23.27 & 662.44 & 21.11 & 610.87 & 10.07 & 1334.30 & 19.47 & 445.00 & 17.83 & 493.93 \\
\cmidrule(l{2pt}){2-14}
 & \textbf{\method} & \textbf{51.21} & \textbf{235.12} & \textbf{51.52} & \textbf{236.31} & \textbf{43.70} & \textbf{337.52} & \textbf{42.24} & \textbf{347.23} & \textbf{32.03} & \textbf{256.40} & \textbf{30.76} & \textbf{270.87} \\
\midrule
\multirow{7}{*}{\rotatebox{90}{$\rho=1/4$}} & UniTraj+HMM & 58.88 & 236.53 & 57.14 & 250.86 & 53.42 & 321.81 & 52.98 & 328.04 & 40.58 & 204.65 & 40.36 & 205.17 \\
 & TransferTraj+HMM & 60.08 & 209.39 & \underline{61.25} & \underline{198.58} & 61.20 & 248.21 & \underline{63.06} & \underline{232.06} & 42.59 & \underline{183.32} & \underline{44.20} & \underline{173.75} \\
 & MTrajRec & 56.83 & 220.31 & 54.65 & 240.10 & 55.25 & 269.46 & 55.65 & 267.02 & \underline{43.86} & 207.76 & 41.25 & 231.33 \\
 & RNTrajRec & \underline{60.52} & \underline{192.46} & 56.51 & 220.85 & \underline{62.13} & \underline{221.39} & 56.27 & 253.90 & 37.38 & 242.37 & 40.63 & 201.91 \\
 & MM-STGED & 47.84 & 411.25 & 47.16 & 407.20 & 50.43 & 355.23 & 49.96 & 369.12 & 36.30 & 366.16 & 36.00 & 359.84 \\
 & PLMTrajRec & 28.01 & 820.08 & 32.50 & 717.07 & 22.07 & 759.41 & 23.27 & 1261.71 & 36.93 & 249.62 & 40.52 & 250.00 \\
\cmidrule(l{2pt}){2-14}
 & \textbf{\method} & \textbf{75.41} & \textbf{101.42} & \textbf{75.25} & \textbf{105.83} & \textbf{75.67} & \textbf{132.25} & \textbf{74.88} & \textbf{132.28} & \textbf{61.44} & \textbf{88.31} & \textbf{59.97} & \textbf{93.38} \\